\documentclass[10pt,twocolumn,letterpaper]{article}

\usepackage[pagenumbers]{cvpr} %

\usepackage{multirow}
\usepackage{colortbl}
\usepackage{tabularx}
\usepackage{dsfont}
\usepackage{makecell}
\usepackage{tikz}
\usepackage{pifont}

\newcommand{\method}{Camsistency\xspace}

\newcommand{\seqname}{Vista4D-Expand\xspace}       %

\definecolor{tabfirst}{rgb}{1, 0.7, 0.7}
\definecolor{tabsecond}{rgb}{1, 0.85, 0.7}
\definecolor{tabthird}{rgb}{1, 1, 0.7}

\newcommand{\first}[1]{\cellcolor{red!25}#1}
\newcommand{\second}[1]{\cellcolor{orange!25}#1}
\newcommand{\third}[1]{\cellcolor{yellow!25}#1}
\newcommand{\legendfirst}{{\setlength{\fboxsep}{1pt}\colorbox{red!25}{red}}}
\newcommand{\legendsecond}{{\setlength{\fboxsep}{1pt}\colorbox{orange!25}{orange}}}
\newcommand{\legendthird}{{\setlength{\fboxsep}{1pt}\colorbox{yellow!25}{yellow}}}

\DeclareMathOperator*{\argmin}{arg\,min}

\definecolor{cvprblue}{rgb}{0.21,0.49,0.74}
\usepackage[pagebackref,breaklinks,colorlinks,allcolors=cvprblue]{hyperref}

\title{\method: Consistent Multi-Trajectory Video Re-Rendering\\via Training-Free Attention Routing}

\author{
Gal Fiebelman$^{\dagger1,2}$ \ \ \
Ishay Be'ery$^{1}$ \ \ \
Ianir Ideses$^{1}$ \ \ \
Sagie Benaim$^{1,2}$
\\[2mm]
\vspace{1em}
$^1$Amazon Prime Video \ \ \
$^2$The Hebrew University of Jerusalem
\\
\small{\url{https://galfiebelman.github.io/camsistency/}}
}

\begin{document}
\twocolumn[{%
\renewcommand\twocolumn[1][]{#1}%
\maketitle
\begin{center}
\centering
\captionsetup{type=figure}
\definecolor{tzin}{RGB}{38,107,178}%
\definecolor{tzv1}{RGB}{232,119,34}%
\definecolor{tzv2}{RGB}{70,70,70}%
\definecolor{tzshare}{RGB}{232,119,34}%
\definecolor{tzref}{RGB}{60,60,60}%
\definecolor{tzbad}{RGB}{215,35,35}%
\definecolor{tzgood}{RGB}{24,152,48}%
\newcommand{\tztime}[1]{\large #1}%
\newcommand{\tzlegs}[1]{\fontsize{8.0}{9.0}\selectfont #1}%
\newcommand{\tztop}[1]{\fontsize{9.8}{11.6}\selectfont #1}%
\newcommand{\tzplus}[1]{\fontsize{11.8}{13.7}\selectfont #1}%
\newcommand{\tzview}[1]{\fontsize{9.0}{10.6}\selectfont #1}%
\newcommand{\tzgroup}[1]{\fontsize{9.0}{10.6}\selectfont #1}%
\begin{tikzpicture}[x=\textwidth, y=\textwidth, every node/.style={inner sep=0pt, outer sep=0pt}]
  \node[anchor=base] at (0.1216,-0.0649) {\tztop{Input video}};
  \node[anchor=base] at (0.3008,-0.0649) {\tztop{Target trajectories}};
  \node[anchor=base] at (0.5100,-0.0433) {\tztop{Vista4D}};
  \node[anchor=base east, inner sep=0pt] at (1.0000,-0.0433) {\tztop{Vista4D + \method}};
  \node[anchor=base] at (0.5100,-0.0649) {\tzview{View 2}};
  \node[anchor=base] at (0.7112,-0.0649) {\tzview{View 1 (donor)}};
  \node[anchor=base] at (0.9124,-0.0649) {\tzview{View 2}};
  \draw[black!55, line width=0.5pt] (0.4224,-0.0180) -- (0.4224,-0.0120) -- (1.0000,-0.0120) -- (1.0000,-0.0180);
  \node[fill=white, inner xsep=5pt, inner ysep=0pt] at (0.7112,-0.0120) {\tzgroup{Re-rendered along the target trajectories}};
  \draw[black!55, line width=0.6pt, -stealth] (0.0210,-0.1942) -- (0.0210,-0.3683);
  \node[rotate=90, text=black!65] at (0.0085,-0.2812) {\tzlegs{time}};
  \fill[tzin, fill opacity=0.32] (0.2238,-0.2322) rectangle (0.2329,-0.2412);
  \node[anchor=west] at (0.2365,-0.2367) {\tzlegs{Input}};
  \draw[tzv1, line width=0.8pt] (0.2911,-0.2328) rectangle (0.2989,-0.2406);
  \node[anchor=west] at (0.3032,-0.2367) {\tzlegs{View 1}};
  \draw[tzv2, line width=0.8pt] (0.2244,-0.2508) rectangle (0.2323,-0.2586);
  \node[anchor=west] at (0.2365,-0.2547) {\tzlegs{View 2}};
  \fill[tzshare] (0.2905,-0.2502) rectangle (0.2995,-0.2592);
  \node[anchor=west] at (0.3032,-0.2547) {\tzlegs{co-revealed}};
  \node at (0.0210,-0.1742) {\tztime{$t_1$}};
  \node[anchor=north west] at (0.0416,-0.1220) {\includegraphics[width=0.16760\textwidth]{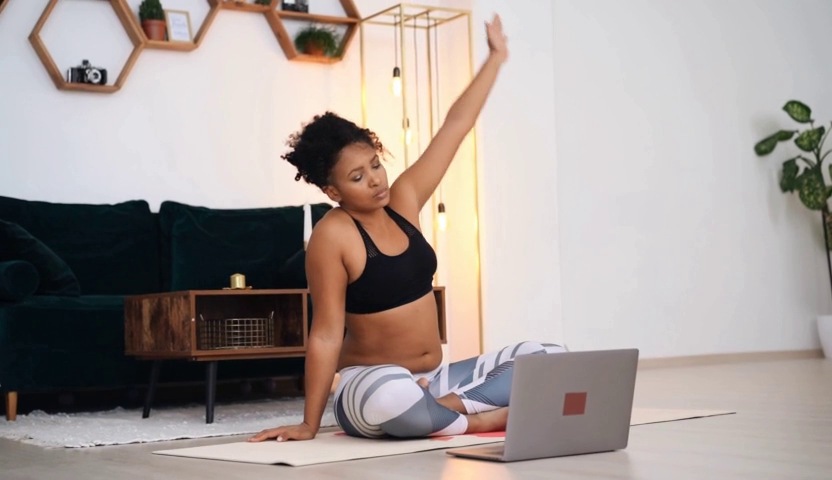}};
  \draw[white, line width=0.9pt] (0.0416,-0.1220) rectangle (0.2092,-0.2187);
  \draw[black!50, line width=0.3pt] (0.0416,-0.1220) rectangle (0.2092,-0.2187);
  \node[anchor=north west] at (0.0378,-0.1258) {\includegraphics[width=0.16760\textwidth]{images/teaser/yoga/input_t1.jpg}};
  \draw[white, line width=0.9pt] (0.0378,-0.1258) rectangle (0.2054,-0.2225);
  \draw[black!50, line width=0.3pt] (0.0378,-0.1258) rectangle (0.2054,-0.2225);
  \node[anchor=north west] at (0.0340,-0.1296) {\includegraphics[width=0.16760\textwidth]{images/teaser/yoga/input_t1.jpg}};
  \draw[white, line width=0.9pt] (0.0340,-0.1296) rectangle (0.2016,-0.2263);
  \draw[black!50, line width=0.3pt] (0.0340,-0.1296) rectangle (0.2016,-0.2263);
  \draw[black!60, line width=1.1pt, -stealth] (0.3954,-0.1742) -- (0.4164,-0.1742);
  \draw[black!14, line width=0.3pt] (0.2138,-0.1242) rectangle (0.3878,-0.2241);
  \fill[tzin, fill opacity=0.32] (0.2703,-0.2078) -- (0.2424,-0.1351) -- (0.2444,-0.1344) -- (0.2464,-0.1337) -- (0.2484,-0.1331) -- (0.2505,-0.1325) -- (0.2525,-0.1320) -- (0.2546,-0.1316) -- (0.2566,-0.1312) -- (0.2587,-0.1308) -- (0.2608,-0.1305) -- (0.2629,-0.1303) -- (0.2650,-0.1301) -- (0.2671,-0.1300) -- (0.2693,-0.1300) -- (0.2714,-0.1300) -- (0.2735,-0.1300) -- (0.2756,-0.1301) -- (0.2777,-0.1303) -- (0.2798,-0.1305) -- (0.2819,-0.1308) -- (0.2840,-0.1312) -- (0.2861,-0.1316) -- (0.2881,-0.1320) -- (0.2902,-0.1325) -- (0.2922,-0.1331) -- (0.2942,-0.1337) -- (0.2962,-0.1344) -- (0.2982,-0.1351) -- cycle;
  \fill[tzv1, fill opacity=0.07] (0.2547,-0.2078) -- (0.2386,-0.1317) -- (0.2419,-0.1310) -- (0.2453,-0.1305) -- (0.2487,-0.1302) -- (0.2521,-0.1300) -- (0.2556,-0.1300) -- (0.2590,-0.1301) -- (0.2624,-0.1303) -- (0.2658,-0.1307) -- (0.2692,-0.1313) -- (0.2725,-0.1320) -- (0.2758,-0.1329) -- (0.2791,-0.1339) -- (0.2823,-0.1350) -- (0.2855,-0.1363) -- (0.2886,-0.1377) -- (0.2917,-0.1393) -- (0.2946,-0.1409) -- (0.2975,-0.1428) -- (0.3003,-0.1447) -- (0.3031,-0.1468) -- (0.3057,-0.1489) -- (0.3082,-0.1512) -- (0.3107,-0.1536) -- (0.3130,-0.1562) -- (0.3152,-0.1588) -- (0.3173,-0.1615) -- (0.3193,-0.1643) -- cycle;
  \fill[tzv2, fill opacity=0.07] (0.2859,-0.2078) -- (0.2593,-0.1346) -- (0.2625,-0.1335) -- (0.2658,-0.1326) -- (0.2691,-0.1318) -- (0.2725,-0.1311) -- (0.2759,-0.1306) -- (0.2793,-0.1302) -- (0.2827,-0.1300) -- (0.2861,-0.1299) -- (0.2895,-0.1300) -- (0.2929,-0.1303) -- (0.2963,-0.1307) -- (0.2997,-0.1312) -- (0.3031,-0.1319) -- (0.3064,-0.1327) -- (0.3097,-0.1337) -- (0.3129,-0.1348) -- (0.3161,-0.1360) -- (0.3192,-0.1374) -- (0.3223,-0.1390) -- (0.3252,-0.1406) -- (0.3282,-0.1424) -- (0.3310,-0.1443) -- (0.3337,-0.1464) -- (0.3364,-0.1486) -- (0.3389,-0.1508) -- (0.3414,-0.1532) -- (0.3437,-0.1557) -- cycle;
  \fill[tzshare, fill opacity=0.82] (0.2975,-0.1428) -- (0.3003,-0.1447) -- (0.3031,-0.1468) -- (0.3057,-0.1489) -- (0.3082,-0.1512) -- (0.3107,-0.1536) -- (0.3130,-0.1562) -- (0.3152,-0.1588) -- (0.3173,-0.1615) -- (0.3193,-0.1643) -- (0.2797,-0.1909) -- (0.2783,-0.1870) -- (0.2957,-0.1416) -- cycle;
  \draw[tzv1, line width=0.89pt, line join=round] (0.2547,-0.2078) -- (0.2386,-0.1317) -- (0.2419,-0.1310) -- (0.2453,-0.1305) -- (0.2487,-0.1302) -- (0.2521,-0.1300) -- (0.2556,-0.1300) -- (0.2590,-0.1301) -- (0.2624,-0.1303) -- (0.2658,-0.1307) -- (0.2692,-0.1313) -- (0.2725,-0.1320) -- (0.2758,-0.1329) -- (0.2791,-0.1339) -- (0.2823,-0.1350) -- (0.2855,-0.1363) -- (0.2886,-0.1377) -- (0.2917,-0.1393) -- (0.2946,-0.1409) -- (0.2975,-0.1428) -- (0.3003,-0.1447) -- (0.3031,-0.1468) -- (0.3057,-0.1489) -- (0.3082,-0.1512) -- (0.3107,-0.1536) -- (0.3130,-0.1562) -- (0.3152,-0.1588) -- (0.3173,-0.1615) -- (0.3193,-0.1643) -- cycle;
  \draw[tzv2, line width=0.89pt, line join=round] (0.2859,-0.2078) -- (0.2593,-0.1346) -- (0.2625,-0.1335) -- (0.2658,-0.1326) -- (0.2691,-0.1318) -- (0.2725,-0.1311) -- (0.2759,-0.1306) -- (0.2793,-0.1302) -- (0.2827,-0.1300) -- (0.2861,-0.1299) -- (0.2895,-0.1300) -- (0.2929,-0.1303) -- (0.2963,-0.1307) -- (0.2997,-0.1312) -- (0.3031,-0.1319) -- (0.3064,-0.1327) -- (0.3097,-0.1337) -- (0.3129,-0.1348) -- (0.3161,-0.1360) -- (0.3192,-0.1374) -- (0.3223,-0.1390) -- (0.3252,-0.1406) -- (0.3282,-0.1424) -- (0.3310,-0.1443) -- (0.3337,-0.1464) -- (0.3364,-0.1486) -- (0.3389,-0.1508) -- (0.3414,-0.1532) -- (0.3437,-0.1557) -- cycle;
  \fill[tzin!65!black] (0.2672,-0.2103) -- (0.2735,-0.2103) -- (0.2762,-0.2048) -- (0.2644,-0.2048) -- cycle;
  \fill[tzin, draw=white, line width=0.42pt, rounded corners=0.73pt] (0.2627,-0.2196) -- (0.2779,-0.2196) -- (0.2779,-0.2103) -- (0.2627,-0.2103) -- cycle;
  \fill[tzv1!65!black] (0.2509,-0.2090) -- (0.2567,-0.2113) -- (0.2613,-0.2073) -- (0.2504,-0.2028) -- cycle;
  \fill[tzv1, draw=white, line width=0.42pt, rounded corners=0.73pt] (0.2433,-0.2159) -- (0.2574,-0.2216) -- (0.2608,-0.2130) -- (0.2468,-0.2073) -- cycle;
  \fill[tzv2!65!black] (0.2822,-0.2095) -- (0.2883,-0.2110) -- (0.2923,-0.2064) -- (0.2809,-0.2035) -- cycle;
  \fill[tzv2, draw=white, line width=0.42pt, rounded corners=0.73pt] (0.2757,-0.2174) -- (0.2904,-0.2211) -- (0.2926,-0.2121) -- (0.2779,-0.2084) -- cycle;
  \node[anchor=north west] at (0.4224,-0.0711) {\includegraphics[width=0.17520\textwidth]{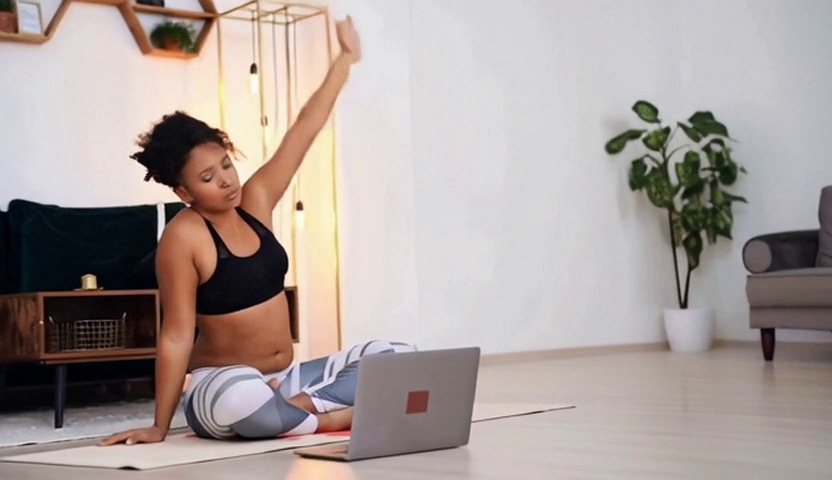}};
  \draw[white, line width=1.3pt] (0.5344,-0.1107) rectangle (0.5963,-0.1471);
  \draw[tzbad, line width=0.7pt] (0.5344,-0.1107) rectangle (0.5963,-0.1471);
  \node[anchor=north west] at (0.4224,-0.1762) {\includegraphics[width=0.17520\textwidth]{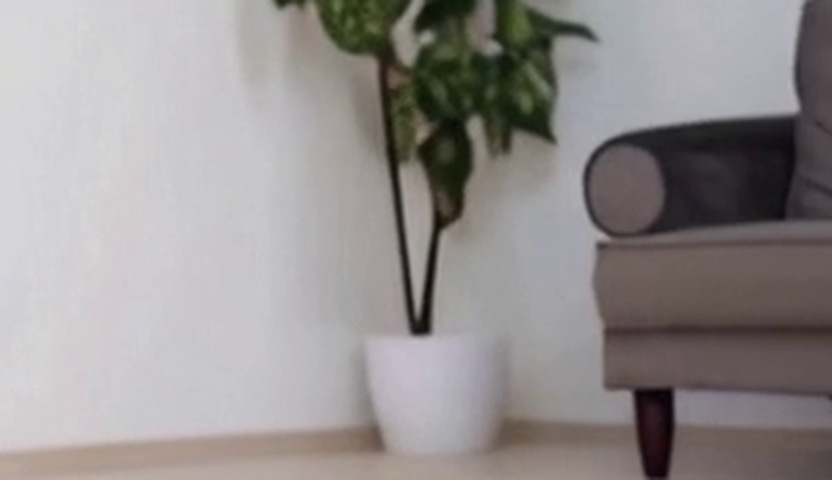}};
  \draw[tzbad, line width=1.4300000000000002pt] (0.4233,-0.1771) rectangle (0.5967,-0.2763);
  \node[anchor=north west] at (0.6236,-0.0711) {\includegraphics[width=0.17520\textwidth]{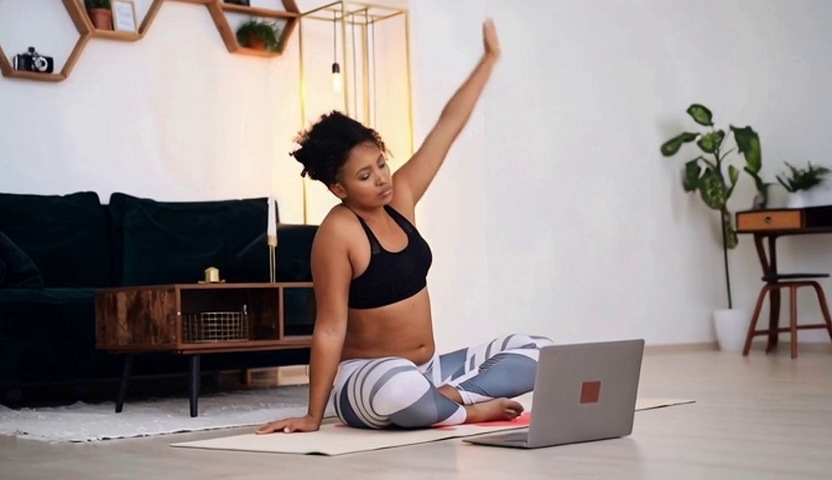}};
  \draw[white, line width=1.3pt] (0.7356,-0.1107) rectangle (0.7975,-0.1471);
  \draw[tzref, line width=0.7pt] (0.7356,-0.1107) rectangle (0.7975,-0.1471);
  \node[anchor=north west] at (0.6236,-0.1762) {\includegraphics[width=0.17520\textwidth]{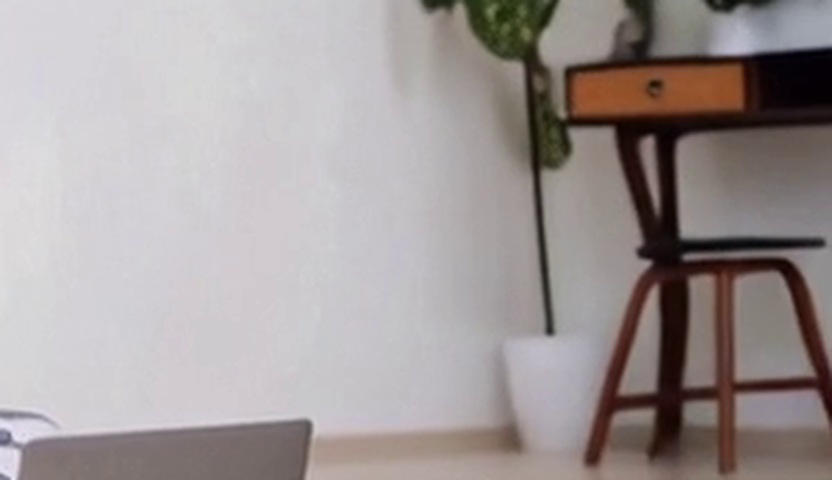}};
  \draw[tzref, line width=1.4300000000000002pt] (0.6245,-0.1771) rectangle (0.7979,-0.2763);
  \node[anchor=north west] at (0.8248,-0.0711) {\includegraphics[width=0.17520\textwidth]{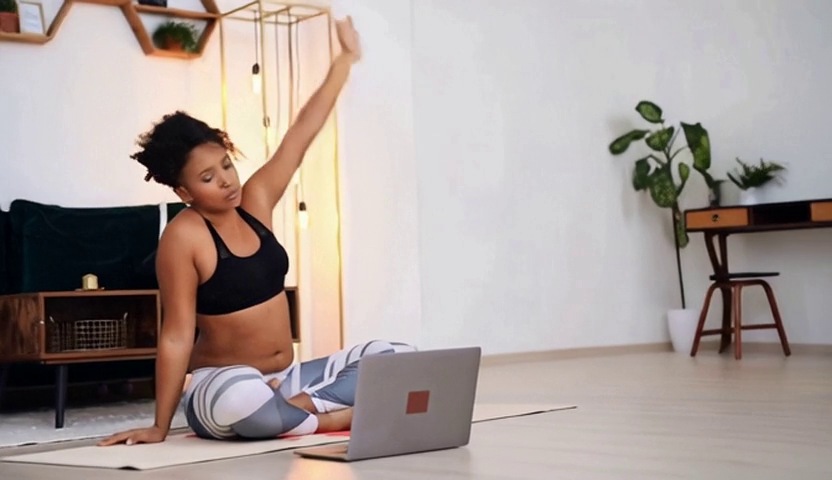}};
  \draw[white, line width=1.3pt] (0.9368,-0.1107) rectangle (0.9987,-0.1471);
  \draw[tzgood, line width=0.7pt] (0.9368,-0.1107) rectangle (0.9987,-0.1471);
  \node[anchor=north west] at (0.8248,-0.1762) {\includegraphics[width=0.17520\textwidth]{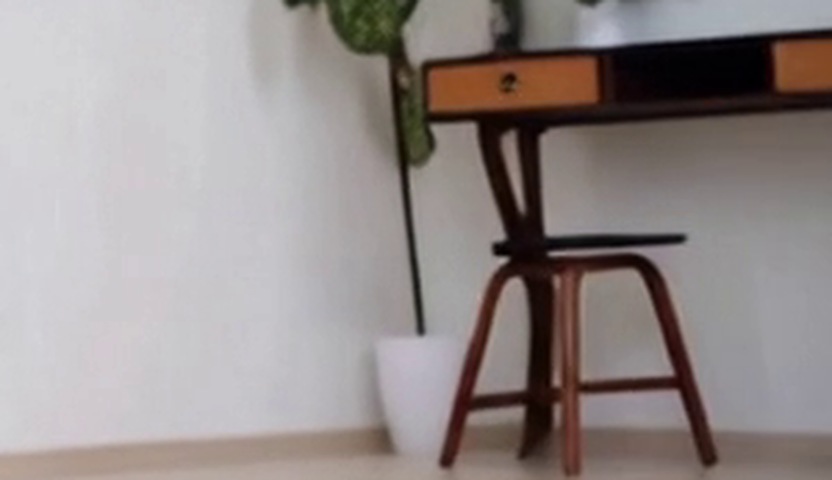}};
  \draw[tzgood, line width=1.4300000000000002pt] (0.8257,-0.1771) rectangle (0.9991,-0.2763);
  \draw[tzbad, line width=1.55pt, line cap=round] (0.6028,-0.1708) -- (0.6184,-0.1708);
  \draw[tzbad, line width=1.55pt, line cap=round] (0.6028,-0.1775) -- (0.6184,-0.1775);
  \draw[tzbad, line width=1.42pt, line cap=round] (0.6065,-0.1831) -- (0.6146,-0.1652);
  \draw[tzgood, line width=1.55pt, line cap=round] (0.8040,-0.1708) -- (0.8196,-0.1708);
  \draw[tzgood, line width=1.55pt, line cap=round] (0.8040,-0.1775) -- (0.8196,-0.1775);
  \node at (0.0210,-0.3883) {\tztime{$t_2$}};
  \node[anchor=north west] at (0.0416,-0.3362) {\includegraphics[width=0.16760\textwidth]{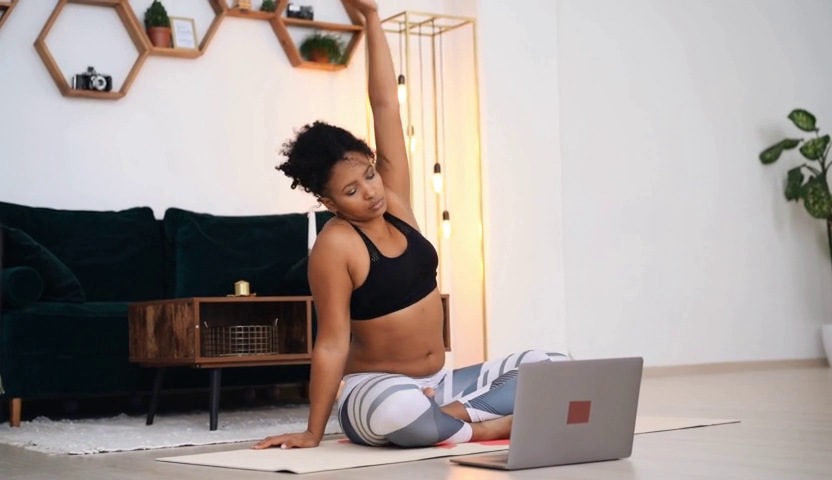}};
  \draw[white, line width=0.9pt] (0.0416,-0.3362) rectangle (0.2092,-0.4329);
  \draw[black!50, line width=0.3pt] (0.0416,-0.3362) rectangle (0.2092,-0.4329);
  \node[anchor=north west] at (0.0378,-0.3400) {\includegraphics[width=0.16760\textwidth]{images/teaser/yoga/input_t2.jpg}};
  \draw[white, line width=0.9pt] (0.0378,-0.3400) rectangle (0.2054,-0.4367);
  \draw[black!50, line width=0.3pt] (0.0378,-0.3400) rectangle (0.2054,-0.4367);
  \node[anchor=north west] at (0.0340,-0.3438) {\includegraphics[width=0.16760\textwidth]{images/teaser/yoga/input_t2.jpg}};
  \draw[white, line width=0.9pt] (0.0340,-0.3438) rectangle (0.2016,-0.4405);
  \draw[black!50, line width=0.3pt] (0.0340,-0.3438) rectangle (0.2016,-0.4405);
  \draw[black!60, line width=1.1pt, -stealth] (0.3954,-0.3883) -- (0.4164,-0.3883);
  \draw[black!14, line width=0.3pt] (0.2138,-0.3384) rectangle (0.3878,-0.4382);
  \fill[tzin, fill opacity=0.32] (0.2703,-0.4220) -- (0.2424,-0.3493) -- (0.2444,-0.3485) -- (0.2464,-0.3479) -- (0.2484,-0.3472) -- (0.2505,-0.3467) -- (0.2525,-0.3462) -- (0.2546,-0.3457) -- (0.2566,-0.3453) -- (0.2587,-0.3450) -- (0.2608,-0.3447) -- (0.2629,-0.3445) -- (0.2650,-0.3443) -- (0.2671,-0.3442) -- (0.2693,-0.3441) -- (0.2714,-0.3441) -- (0.2735,-0.3442) -- (0.2756,-0.3443) -- (0.2777,-0.3445) -- (0.2798,-0.3447) -- (0.2819,-0.3450) -- (0.2840,-0.3453) -- (0.2861,-0.3457) -- (0.2881,-0.3462) -- (0.2902,-0.3467) -- (0.2922,-0.3472) -- (0.2942,-0.3479) -- (0.2962,-0.3485) -- (0.2982,-0.3493) -- cycle;
  \fill[tzv1, fill opacity=0.07] (0.2470,-0.4220) -- (0.2564,-0.3447) -- (0.2598,-0.3452) -- (0.2632,-0.3458) -- (0.2665,-0.3466) -- (0.2698,-0.3475) -- (0.2731,-0.3486) -- (0.2763,-0.3498) -- (0.2794,-0.3512) -- (0.2825,-0.3527) -- (0.2855,-0.3543) -- (0.2884,-0.3561) -- (0.2913,-0.3580) -- (0.2941,-0.3600) -- (0.2967,-0.3621) -- (0.2993,-0.3643) -- (0.3018,-0.3667) -- (0.3042,-0.3692) -- (0.3064,-0.3717) -- (0.3086,-0.3744) -- (0.3106,-0.3771) -- (0.3125,-0.3800) -- (0.3143,-0.3829) -- (0.3160,-0.3859) -- (0.3175,-0.3890) -- (0.3189,-0.3921) -- (0.3201,-0.3953) -- (0.3212,-0.3985) -- (0.3222,-0.4018) -- cycle;
  \fill[tzv2, fill opacity=0.07] (0.2937,-0.4220) -- (0.2869,-0.3444) -- (0.2903,-0.3442) -- (0.2937,-0.3441) -- (0.2971,-0.3442) -- (0.3006,-0.3444) -- (0.3040,-0.3448) -- (0.3073,-0.3453) -- (0.3107,-0.3460) -- (0.3140,-0.3468) -- (0.3173,-0.3478) -- (0.3205,-0.3489) -- (0.3237,-0.3501) -- (0.3268,-0.3515) -- (0.3299,-0.3531) -- (0.3329,-0.3547) -- (0.3358,-0.3565) -- (0.3387,-0.3584) -- (0.3414,-0.3605) -- (0.3441,-0.3626) -- (0.3466,-0.3649) -- (0.3491,-0.3673) -- (0.3514,-0.3698) -- (0.3537,-0.3723) -- (0.3558,-0.3750) -- (0.3578,-0.3778) -- (0.3597,-0.3807) -- (0.3614,-0.3836) -- (0.3630,-0.3866) -- cycle;
  \fill[tzshare, fill opacity=0.82] (0.2967,-0.3621) -- (0.2993,-0.3643) -- (0.3018,-0.3667) -- (0.3042,-0.3692) -- (0.3064,-0.3717) -- (0.3086,-0.3744) -- (0.3106,-0.3771) -- (0.3125,-0.3800) -- (0.3143,-0.3829) -- (0.3160,-0.3859) -- (0.3175,-0.3890) -- (0.3189,-0.3921) -- (0.3201,-0.3953) -- (0.3212,-0.3985) -- (0.3222,-0.4018) -- (0.2926,-0.4097) -- (0.2893,-0.3724) -- (0.2941,-0.3600) -- cycle;
  \draw[tzv1, line width=0.89pt, line join=round] (0.2470,-0.4220) -- (0.2564,-0.3447) -- (0.2598,-0.3452) -- (0.2632,-0.3458) -- (0.2665,-0.3466) -- (0.2698,-0.3475) -- (0.2731,-0.3486) -- (0.2763,-0.3498) -- (0.2794,-0.3512) -- (0.2825,-0.3527) -- (0.2855,-0.3543) -- (0.2884,-0.3561) -- (0.2913,-0.3580) -- (0.2941,-0.3600) -- (0.2967,-0.3621) -- (0.2993,-0.3643) -- (0.3018,-0.3667) -- (0.3042,-0.3692) -- (0.3064,-0.3717) -- (0.3086,-0.3744) -- (0.3106,-0.3771) -- (0.3125,-0.3800) -- (0.3143,-0.3829) -- (0.3160,-0.3859) -- (0.3175,-0.3890) -- (0.3189,-0.3921) -- (0.3201,-0.3953) -- (0.3212,-0.3985) -- (0.3222,-0.4018) -- cycle;
  \draw[tzv2, line width=0.89pt, line join=round] (0.2937,-0.4220) -- (0.2869,-0.3444) -- (0.2903,-0.3442) -- (0.2937,-0.3441) -- (0.2971,-0.3442) -- (0.3006,-0.3444) -- (0.3040,-0.3448) -- (0.3073,-0.3453) -- (0.3107,-0.3460) -- (0.3140,-0.3468) -- (0.3173,-0.3478) -- (0.3205,-0.3489) -- (0.3237,-0.3501) -- (0.3268,-0.3515) -- (0.3299,-0.3531) -- (0.3329,-0.3547) -- (0.3358,-0.3565) -- (0.3387,-0.3584) -- (0.3414,-0.3605) -- (0.3441,-0.3626) -- (0.3466,-0.3649) -- (0.3491,-0.3673) -- (0.3514,-0.3698) -- (0.3537,-0.3723) -- (0.3558,-0.3750) -- (0.3578,-0.3778) -- (0.3597,-0.3807) -- (0.3614,-0.3836) -- (0.3630,-0.3866) -- cycle;
  \fill[tzin!65!black] (0.2672,-0.4245) -- (0.2735,-0.4245) -- (0.2762,-0.4190) -- (0.2644,-0.4190) -- cycle;
  \fill[tzin, draw=white, line width=0.42pt, rounded corners=0.73pt] (0.2627,-0.4338) -- (0.2779,-0.4338) -- (0.2779,-0.4245) -- (0.2627,-0.4245) -- cycle;
  \fill[tzv1!65!black] (0.2429,-0.4218) -- (0.2477,-0.4259) -- (0.2534,-0.4236) -- (0.2444,-0.4158) -- cycle;
  \fill[tzv1, draw=white, line width=0.42pt, rounded corners=0.73pt] (0.2335,-0.4259) -- (0.2449,-0.4359) -- (0.2510,-0.4289) -- (0.2396,-0.4189) -- cycle;
  \fill[tzv2!65!black] (0.2897,-0.4226) -- (0.2952,-0.4257) -- (0.3003,-0.4222) -- (0.2899,-0.4165) -- cycle;
  \fill[tzv2, draw=white, line width=0.42pt, rounded corners=0.73pt] (0.2813,-0.4286) -- (0.2946,-0.4360) -- (0.2991,-0.4279) -- (0.2858,-0.4205) -- cycle;
  \node[anchor=north west] at (0.4224,-0.2852) {\includegraphics[width=0.17520\textwidth]{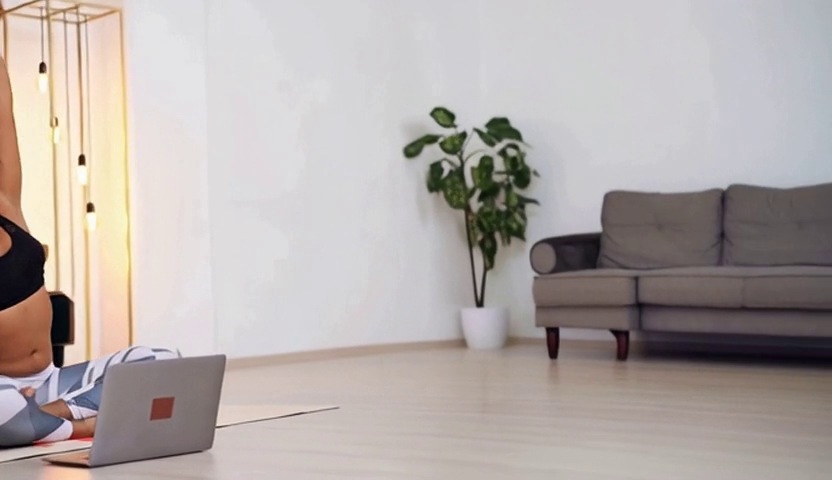}};
  \draw[white, line width=1.3pt] (0.5344,-0.3248) rectangle (0.5963,-0.3612);
  \draw[tzbad, line width=0.7pt] (0.5344,-0.3248) rectangle (0.5963,-0.3612);
  \node[anchor=north west] at (0.4224,-0.3903) {\includegraphics[width=0.17520\textwidth]{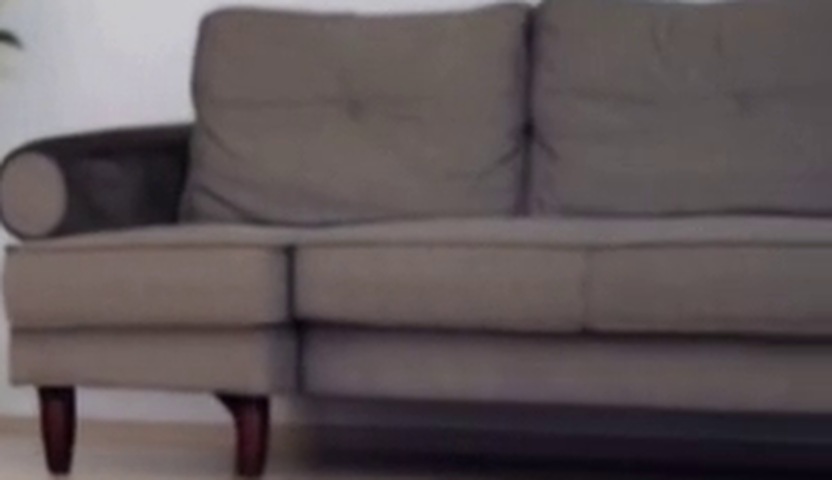}};
  \draw[tzbad, line width=1.4300000000000002pt] (0.4233,-0.3912) rectangle (0.5967,-0.4905);
  \node[anchor=north west] at (0.6236,-0.2852) {\includegraphics[width=0.17520\textwidth]{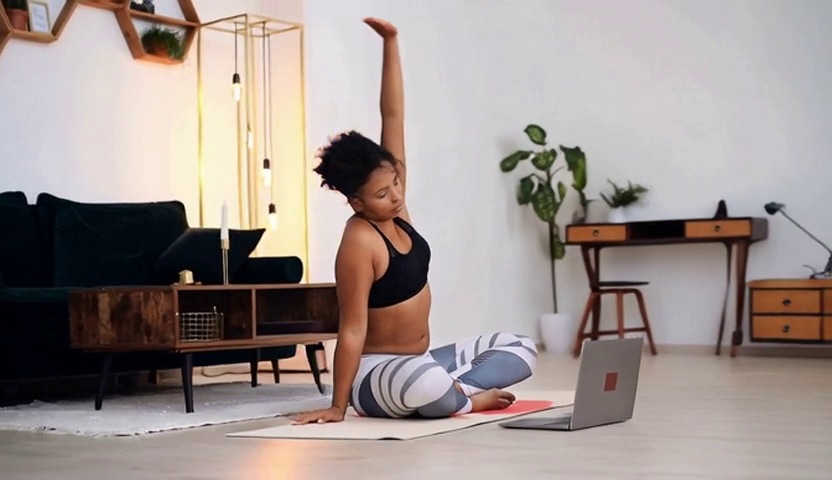}};
  \draw[white, line width=1.3pt] (0.7356,-0.3248) rectangle (0.7975,-0.3612);
  \draw[tzref, line width=0.7pt] (0.7356,-0.3248) rectangle (0.7975,-0.3612);
  \node[anchor=north west] at (0.6236,-0.3903) {\includegraphics[width=0.17520\textwidth]{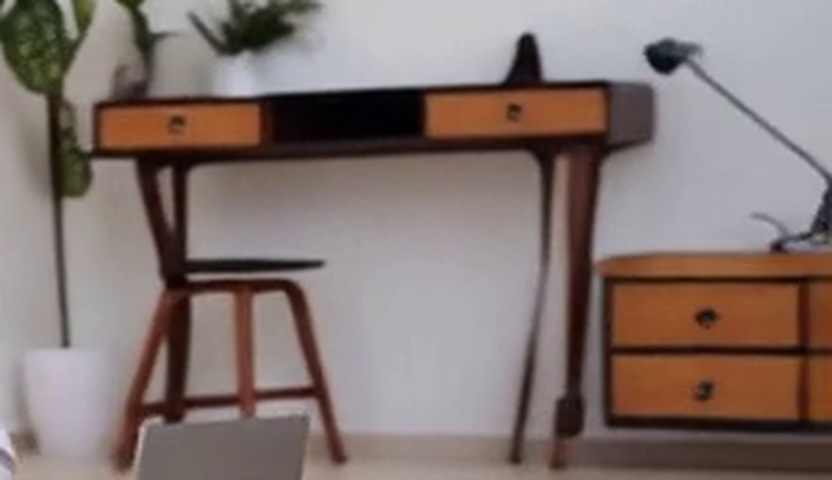}};
  \draw[tzref, line width=1.4300000000000002pt] (0.6245,-0.3912) rectangle (0.7979,-0.4905);
  \node[anchor=north west] at (0.8248,-0.2852) {\includegraphics[width=0.17520\textwidth]{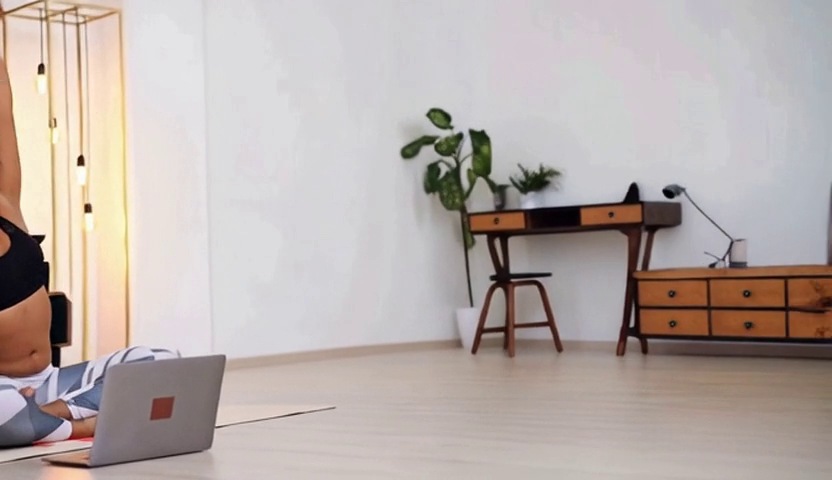}};
  \draw[white, line width=1.3pt] (0.9217,-0.3248) rectangle (0.9848,-0.3612);
  \draw[tzgood, line width=0.7pt] (0.9217,-0.3248) rectangle (0.9848,-0.3612);
  \node[anchor=north west] at (0.8248,-0.3903) {\includegraphics[width=0.17520\textwidth]{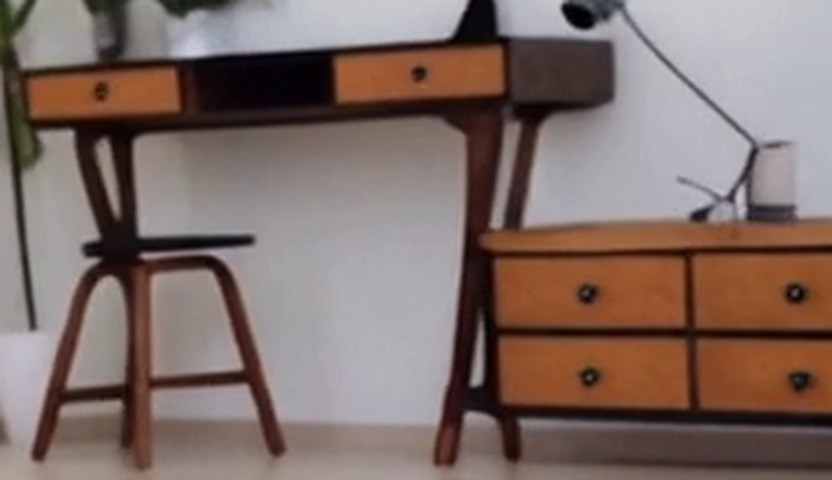}};
  \draw[tzgood, line width=1.4300000000000002pt] (0.8257,-0.3912) rectangle (0.9991,-0.4905);
  \draw[tzbad, line width=1.55pt, line cap=round] (0.6028,-0.3849) -- (0.6184,-0.3849);
  \draw[tzbad, line width=1.55pt, line cap=round] (0.6028,-0.3917) -- (0.6184,-0.3917);
  \draw[tzbad, line width=1.42pt, line cap=round] (0.6065,-0.3972) -- (0.6146,-0.3794);
  \draw[tzgood, line width=1.55pt, line cap=round] (0.8040,-0.3849) -- (0.8196,-0.3849);
  \draw[tzgood, line width=1.55pt, line cap=round] (0.8040,-0.3917) -- (0.8196,-0.3917);
\end{tikzpicture}
\vspace{-5mm}
\caption{Given an input video and target camera trajectories (left), the goal is to re-render the video along each trajectory, such that the views are consistent. \method{} is a plug-and-play method that achieves this with frozen camera-controlled video diffusion models, without any training. It adds no geometry estimation to the backbone, and instead uses the geometric correspondences implicit in its attention. In \textcolor[RGB]{232,119,34}{co-revealed regions}, which are visible in both views but not in the input video, View~2 of Vista4D~\cite{lin2026vista4d} is inconsistent with View~1, the donor (\textcolor[RGB]{215,35,35}{red boxes}), whereas with \method{} the two views are consistent (\textcolor[RGB]{24,152,48}{green boxes}).}
\label{fig:teaser}
\end{center}
}]

\def\thefootnote{$\dagger$}\footnotetext{Work was done during an internship at Amazon}
\begin{abstract}
Camera-controlled video diffusion models re-render a monocular video of a dynamic scene along a novel camera trajectory. Along multiple trajectories, however, they generate each view independently, and the views are inconsistent in the \emph{unobserved} regions, those not visible in the input video. Existing approaches either train on scarce multi-view video data or warp the views with error-prone depth. We present \method, a training-free framework that adds no geometry estimation to the backbone, and instead uses the geometric correspondences implicit in its attention. Our key insight is that the attention of a frozen camera-controlled model already separates unobserved from observed content, and locates the corresponding content in a previously generated view. Building on this, a grounding gate detects the unobserved tokens of each new view, and cross-view attention routing aligns only their content with a previously generated view, keeping the observed regions faithful to the input video. Across three backbones from two model families, \method increases the ratio of matched pixels between views in unobserved regions by up to 2.8$\times$, outperforms methods that enforce consistency through explicit geometry, and improves the held-out PSNR of 4D reconstruction in these regions by up to 4.2~dB.
\end{abstract}
\vspace{-6mm}

\section{Introduction}
\label{sec:intro}

Camera-controlled video diffusion models re-render a monocular video of a dynamic scene along a novel camera trajectory~\cite{van2024generative, bai2025recammaster, yu2025trajectorycrafter, ren2025gen3c, park2026redirector, lin2026vista4d, van2026anyview, li2026cameraanything}. Many applications, however, require several consistent views of the same scene, from virtual multi-camera filming~\cite{bai2025syncammaster} to 4D reconstruction~\cite{wu2025cat4d}. We therefore consider \emph{consistent multi-trajectory video re-rendering}. Given a monocular input video and $M$ target camera trajectories, the goal is to generate $M$ videos, one along each trajectory, that are faithful to the input video and consistent with one another. Consistency matters most in the \emph{unobserved} regions, those not visible in the input video, which it does not constrain.

Existing camera-controlled models condition either on the input video~\cite{bai2025recammaster, van2026anyview} or on 3D geometry estimated from it~\cite{yu2025trajectorycrafter, lin2026vista4d, cao2026freeorbit4d}, and generate each view independently. Since the unobserved regions admit many plausible completions, the model samples a different one per view, and the views are inconsistent there (Fig.~\ref{fig:teaser}). Methods trained on multi-view video data~\cite{xu2026camerasquad, fu2026plenoptic, lee2026memory} are tied to their backbone and training data, which is scarce for dynamic scenes. Training-free methods~\cite{park2026zero4d, wang2025chronosobserver} couple fixed viewpoints by warping with monocular depth, and inherit its errors~\cite{lin2026vista4d, lee2026mvtrack4gen}. Simpler alternatives, such as conditioning on the previous view or sharing attention across views~\cite{khachatryan2023text2video, tewel2024training}, alter the observed regions. A method should therefore detect the unobserved regions and align only those, without training and without adding geometry estimation to the backbone.

Our key insight is that the attention of a frozen camera-controlled model already encodes what such an alignment requires. To re-render the input video, each target token attends to the input-video tokens in which its content is visible, whereas unobserved tokens, which have no such counterpart, attend less to the input video. The attention thus identifies the unobserved regions without adding any geometry estimation. Moreover, when conditioned on a previously generated view, the model re-renders it along the new trajectory, and the unobserved tokens whose content that view shows attend to the corresponding location (Sec.~\ref{sec:attention}).

Building on this insight, we present \method, a training-free framework for this task (Fig.~\ref{fig:teaser}). \method generates the views sequentially, and aligns each new view with a previously generated view, termed the \emph{donor}, through two components. First, a \emph{grounding gate} detects unobserved tokens of the new view from their attention to the input video. Second, \emph{cross-view attention routing} denoises the new view in two branches of the frozen model, conditioned on the input video and the donor, and takes the attention outputs of the unobserved tokens from the latter. The unobserved regions thus follow the donor, while observed regions continue to follow the input video. With more views, each takes the closest previously generated view as its donor. Since \method only modifies the attention outputs of a frozen model, it aligns the views without depth estimation and applies to any camera-controlled model that conditions on the input video through joint self-attention, such as ReCamMaster~\cite{bai2025recammaster}, Vista4D~\cite{lin2026vista4d} and AnyView~\cite{van2026anyview}.

We evaluate \method on three backbones from two model families, including the geometry-conditioned Vista4D, on in-the-wild videos~\cite{pont20172017, wang2024humanvid} and AnyViewBench~\cite{van2026anyview}. \method improves every view-consistency metric of each backbone with two and four views, while largely preserving fidelity, camera accuracy and visual quality, and is more consistent than training-free methods that warp with depth.

Our main contributions are: \textbf{(1).} We show that the attention of a frozen camera-controlled video model to the input video separates observed from unobserved regions, and that its attention to a previously generated view locates the corresponding content more than an order of magnitude more often than chance. \textbf{(2).} We introduce \method, to the best of our knowledge the first training-free method that aligns only the unobserved regions of multiple views of a frozen camera-controlled  model, with a grounding gate that detects the unobserved tokens and cross-view attention routing that aligns them. \textbf{(3).} We demonstrate across three backbones from two model families that \method increases the ratio of matched pixels in unobserved regions by up to 2.8$\times$, outperforms methods that enforce consistency through explicit geometry, and improves 4D reconstruction in these regions by up to 4.2~dB.

\begin{figure*}[t]
    \centering
    \includegraphics[width=\textwidth]{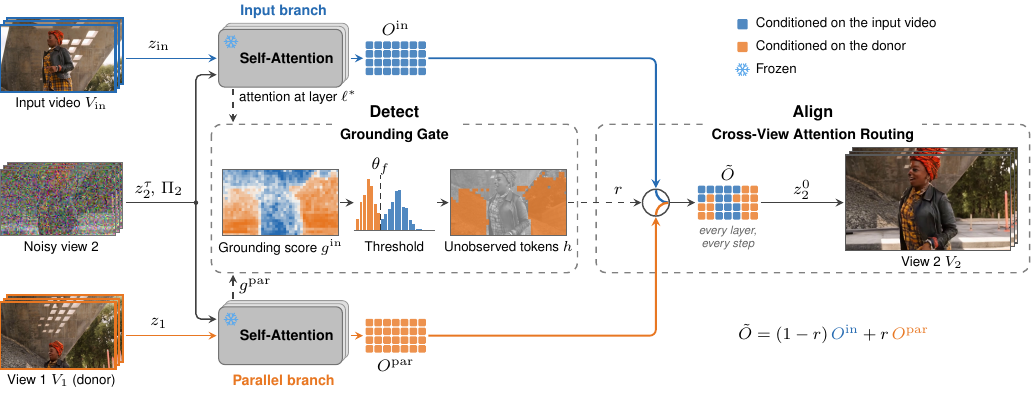}
    \vspace{-6mm}
    \caption{\textbf{Overview of \method.} Given an input video $V_{\mathrm{in}}$, a target trajectory $\Pi_2$ and a previously generated view $V_1$ (the donor), we denoise the latent $z_2^{\tau}$ of a new view $V_2$ in two branches of the frozen model. The \textcolor[RGB]{38,107,178}{input branch} is conditioned on the input video, and the \textcolor[RGB]{232,119,34}{parallel branch} on the donor. First, the grounding gate (center, Sec.~\ref{sec:grounding}) computes the grounding score $g^{\mathrm{in}}$ of each target token and thresholds the scores of each frame at $\theta_f$, which yields the mask $h$ of \textcolor[RGB]{232,119,34}{unobserved tokens}. Then, cross-view attention routing (right, Sec.~\ref{sec:routing}) keeps in the routing mask $r$ the unobserved tokens whose grounding score over the donor, $g^{\mathrm{par}}$, exceeds $g^{\mathrm{in}}$. It takes the attention outputs of these tokens from the \textcolor[RGB]{232,119,34}{parallel branch} and those of all other tokens from the \textcolor[RGB]{38,107,178}{input branch}, and the routed output $\tilde{O}$ replaces them in both branches.}

        \vspace{-6mm}

    \label{fig:overview}
\end{figure*}

\section{Related Work}
\label{sec:related}

\noindent \textbf{Camera-Controlled Video-to-Video Generation.}
Building on camera control in text- and image-to-video diffusion models~\cite{wang2024motionctrl, he2025cameractrl, bahmani2025ac3d}, recent methods re-render an existing video along a novel trajectory~\cite{van2024generative, ren2025gen3c, xiao2025trajectory, huang2025spacetimepilot, chen2026beyond, li2026cameraanything, park2026redirector}, conditioning either on the input video directly or on geometry estimated from it. Among input-conditioned methods, ReCamMaster~\cite{bai2025recammaster} concatenates the input and generated videos along the frame axis, and AnyView~\cite{van2026anyview} supports extreme viewpoint changes. Geometry-conditioned methods, such as TrajectoryCrafter~\cite{yu2025trajectorycrafter} and Vista4D~\cite{lin2026vista4d}, condition on point-cloud renders of the target view. Without training, FreeOrbit4D~\cite{cao2026freeorbit4d} completes the 4D geometry of the input video to guide large-angle re-rendering. Applied to multiple trajectories, all these methods generate each view independently, so the unobserved content differs across views.

\smallskip
\noindent \textbf{Multi-Trajectory Video-to-Video Generation.}
Generating consistent views of a dynamic scene has been studied for a set of fixed cameras~\cite{bai2025syncammaster, fiebelman2026mv, wu2025cat4d, jeong2025reangle}, and for multiple camera trajectories from text or images~\cite{kuang2024collaborative, xu2024cavia}. Re-rendering a given video along multiple camera trajectories, however, has only recently been addressed, through training on multi-view video data~\cite{xu2026camerasquad, fu2026plenoptic, lee2026memory} or lifting the input video to 4D~\cite{zhu2026demiurge, zanjani2026syncvid}. These methods are tied to their backbone. Training-free methods, such as Zero4D~\cite{park2026zero4d}, S$^2$VG~\cite{dai2025s2vg} and ChronosObserver~\cite{wang2025chronosobserver}, instead couple fixed target viewpoints through depth-based warping, and are limited by the accuracy of monocular depth estimation. In contrast, \method requires no training and adds no geometry estimation to the backbone, and aligns only the unobserved regions through the model's own attention.

\smallskip
\noindent \textbf{Correspondence and Attention Control in Diffusion Models.}
Pretrained diffusion models implicitly encode correspondences, both in the features of image models~\cite{tang2023emergent} and in the attention of video diffusion transformers~\cite{nam2026emergent}, including those between the generated and input videos of a camera-controlled model~\cite{lee2026mvtrack4gen}. Recent methods strengthen these correspondences through training~\cite{lee2026mvtrack4gen, kwon2025cameo, ni2026gad, yang2026gear}. Without training, sharing attention across frames, images or views has proven effective for editing and consistency~\cite{hertz2022prompt, tumanyan2023plug, cao2023masactrl, khachatryan2023text2video, geyer2024tokenflow, tewel2024training, zhou2024storydiffusion, ye2025consissyn}. In language models, the attention to the context has further been used to detect hallucinations, with a trained classifier~\cite{chuang2024lookback}. In contrast, \method uses the attention of a frozen model at inference, to detect unobserved content and to align only this content across views.

\section{Method}
\label{sec:method}

Given an input video $V_{\mathrm{in}}$, $M$ target camera trajectories $\{\Pi_m\}_{m=1}^{M}$ that start at the input camera, and a frozen camera-controlled video diffusion model $\mathcal{G}$, our goal is to generate a view $V_m$ along each $\Pi_m$ such that the views are consistent with one another, including in the unobserved regions, while each remains faithful to the input video. As illustrated in Fig.~\ref{fig:overview}, \method achieves this by detecting the unobserved tokens of each new view with a grounding gate, and aligning their content with a previously generated view through cross-view attention routing. We review camera-controlled video diffusion models (Sec.~\ref{sec:prelim}), introduce the grounding gate (Sec.~\ref{sec:grounding}) and cross-view attention routing (Sec.~\ref{sec:routing}), and generalize \method to an arbitrary number of views (Sec.~\ref{sec:multiview}).

\subsection{Preliminaries}
\label{sec:prelim}

Camera-controlled video diffusion models re-render an input video $V_{\mathrm{in}}$ along a target camera trajectory $\Pi$. A 3D VAE encoder $\mathcal{E}$ first compresses the input video into a latent $z_{\mathrm{in}} = \mathcal{E}(V_{\mathrm{in}})$. Starting from Gaussian noise $z^{T} \sim \mathcal{N}(0, I)$, a diffusion transformer (DiT)~\cite{peebles2023scalable} then denoises the target latent over $T$ steps, conditioned on $z_{\mathrm{in}}$ and $\Pi$. At each denoising step $\tau$, the model predicts:
\begin{equation}
\hat{u}^{\tau} = \mathcal{G}\big(z^{\tau}, \tau, z_{\mathrm{in}}, \Pi\big),
\label{eq:denoise}
\end{equation}
where $z^{\tau}$ is the noisy target latent and $\hat{u}^{\tau}$ is the prediction of the model. The clean latent $z^{0}$ is finally decoded into the generated video $V = \mathcal{D}(z^{0})$ by the VAE decoder $\mathcal{D}$.

\method operates on camera-controlled video diffusion models whose DiT conditions the target latent on the input video through joint self-attention. Both latents are patchified into sequences of tokens, $X = \texttt{patchify}(z^{\tau})$ and $C = \texttt{patchify}(z_{\mathrm{in}})$, where $X \in \mathbb{R}^{L \times d}$ are the target tokens, $C \in \mathbb{R}^{L_c \times d}$ are the conditioning tokens, $L$ and $L_c$ denote their sequence lengths, and $d$ is the token dimension. Geometry-conditioned models additionally include in $C$ the tokens of a point-cloud render of the input video along $\Pi$. Each self-attention layer attends jointly over both sequences. For the target tokens, its attention weights and outputs are:
\begin{align}
A &= \mathrm{softmax}\Big(X W_Q \big([X; C]\, W_K\big)^{\top} / \sqrt{d_k}\,\Big), \label{eq:attn_weights}\\
O &= A\,[X; C]\, W_V, \label{eq:attn_out}
\end{align}
where $[\,\cdot\,;\,\cdot\,]$ denotes concatenation along the token axis, $W_Q$, $W_K$ and $W_V$ are the learned query, key and value projections, and $d_k$ is the head dimension. Each layer computes Eqs.~\ref{eq:attn_weights} and~\ref{eq:attn_out} in $H$ heads, and we denote by $\bar{A}$ the attention weights averaged over heads. Since the softmax normalizes each row of $A \in \mathbb{R}^{L \times (L + L_c)}$ over both sequences, the attention of each target token is divided between the $L$ target tokens and the $L_c$ conditioning tokens.

\subsection{Grounding Gate}
\label{sec:grounding}

Since the model $\mathcal{G}$ generates each view independently (Eq.~\ref{eq:denoise}), the content of each generated view that is not visible in the input video is not constrained to be consistent across the views. To align only this \emph{unobserved} content, we first introduce a \emph{grounding gate}, which detects the unobserved tokens of a view, namely the target tokens whose content is not visible in the input video at the same frame. The gate assigns each target token a grounding score, and thresholds the scores to obtain a binary mask. This mask separates the unobserved tokens from the \emph{observed} tokens, whose content is visible in the input video.

\smallskip
\noindent \textbf{Grounding Score.}
Given the head-averaged attention weights $\bar{A}$ of a self-attention layer (Eq.~\ref{eq:attn_weights}), we define the \emph{grounding score} of target token $i$ as the total attention that it assigns to the conditioning tokens:
\begin{equation}
g_i = \sum_{j=1}^{L_c} \bar{A}_{i,\,L + j},
\label{eq:grounding}
\end{equation}
where $\bar{A}_{i,\,L + j}$ is the attention weight from target token $i$ to the $j$-th conditioning token. Intuitively, a high grounding score indicates that the content of the token is visible in the input video, since the token attends to the conditioning tokens that contain this content. A low grounding score indicates that its content is unobserved, since no such conditioning tokens exist, as illustrated in Fig.~\ref{fig:attention} and analyzed in Sec.~\ref{sec:attention}. We compute the grounding score at each denoising step, at a single self-attention layer $\ell^{*}$. We select $\ell^{*}$ once per model, as the layer whose scores best separate the observed and unobserved regions of held-out videos. Additional details are provided in Sec.~\ref{sec:imp_details}.

\smallskip
\noindent \textbf{Per-Frame Threshold.}
To separate the unobserved tokens from the observed ones, we threshold the grounding scores into a binary mask. Since the unobserved region changes from frame to frame as the camera moves along its trajectory, we compute a separate threshold $\theta_f$ for each latent frame $f$. Specifically, we fit a two-component Gaussian mixture to the scores $\{g_i : f(i) = f\}$ of the target tokens in frame $f$, where $f(i)$ denotes the latent frame of token $i$. As a low grounding score indicates unobserved content, the component with the lower mean represents the unobserved tokens, and we set $\theta_f$ to the score at which the two weighted components are equal. As the mixture partitions the scores of every frame, including frames with no unobserved content, we additionally compute the separation $\delta_f$ of its two components, measured by Ashman's D~\cite{ashman1994detecting}:
\begin{align}
w_{f,1}\,\mathcal{N}\big(\theta_f;\mu_{f,1},\sigma_{f,1}^2\big) &= w_{f,2}\,\mathcal{N}\big(\theta_f;\mu_{f,2},\sigma_{f,2}^2\big), \label{eq:threshold}\\
\delta_f &= \sqrt{2}\,\frac{|\mu_{f,1}-\mu_{f,2}|}{\sqrt{\sigma_{f,1}^2+\sigma_{f,2}^2}}, \label{eq:ashman}
\end{align}
where $\mathcal{N}(\cdot\,;\mu,\sigma^2)$ is the Gaussian density, $w_{f,k}$, $\mu_{f,k}$ and $\sigma_{f,k}$ are the weight, mean and standard deviation of component $k \in \{1, 2\}$ in frame $f$, ordered such that $\mu_{f,1} < \mu_{f,2}$, and $\theta_f$ is the solution of Eq.~\ref{eq:threshold} that lies between $\mu_{f,1}$ and $\mu_{f,2}$. If Eq.~\ref{eq:threshold} has no solution between the means, we set $\theta_f = \mu_{f,1}$. We threshold frame $f$ only if $\delta_f$ exceeds $\delta_{f_0}$, the separation of the first latent frame $f_0$. Since every target trajectory starts at the input camera, $f_0$ contains no unobserved content. The mask of unobserved tokens is:
\begin{equation}
h_i = \mathds{1}\big[g_i < \theta_{f(i)}\big] \cdot \mathds{1}\big[\delta_{f(i)} > \delta_{f_0}\big],
\label{eq:halluc}
\end{equation}
where $h_i = 1$ marks token $i$ as unobserved.

\subsection{Cross-View Attention Routing}
\label{sec:routing}

Given the mask of unobserved tokens (Eq.~\ref{eq:halluc}), we next align the content of these tokens with a previously generated view, termed the \emph{donor}. To this end, we propose \emph{cross-view attention routing}, which redirects the attention of the unobserved tokens from the input video to the donor. We first describe it for two views, where $V_1$ is generated by the unmodified model (Eq.~\ref{eq:denoise}) and serves as the donor for $V_2$. Both views are generated from the same initial noise.
As described in Sec.~\ref{sec:prelim}, the model $\mathcal{G}$ re-renders its conditioning video $V_{\mathrm{in}}$ along a target trajectory $\Pi$. Conditioning $\mathcal{G}$ on the clean latent $z_1$ of $V_1$ instead of $z_{\mathrm{in}}$ therefore re-renders the donor along the trajectory $\Pi_2$ of $V_2$. We exploit this by denoising $V_2$ in two branches of the frozen model:

\begin{equation}
\begin{aligned}
\text{Input branch: } & \mathcal{G}\big(z_2^{\tau}, \tau, z_{\mathrm{in}}, \Pi_2\big), \\
\text{Parallel branch: } & \mathcal{G}\big(z_2^{\tau}, \tau, z_1, \Pi_2\big),
\end{aligned}
\label{eq:branches}
\end{equation}
where $z_2^{\tau}$ is the noisy latent of $V_2$ at denoising step $\tau$, and $z_{\mathrm{in}}$ and $z_1$ are the latents of the input video and of the donor, respectively. The two branches share the noisy latent and the target trajectory, and differ only in their conditioning video. As both $V_{\mathrm{in}}$ and $V_1$ start at the input camera, $\Pi_2$ is expressed relative to the same first frame in both branches. For geometry-conditioned models, both receive the same point-cloud render of the input video along $\Pi_2$. Additional details are provided in Sec.~\ref{sec:imp_details}.

We then select the tokens that are routed to the donor. Routing all target tokens would condition the entire view on $V_1$ instead of the input video. We therefore route only the unobserved tokens, and among them only those whose grounding score is higher in the parallel branch than in the input branch. Specifically, we define the \emph{routing mask} as:
\begin{equation}
r_i = h_i \cdot \mathds{1}\big[g^{\mathrm{par}}_i > g^{\mathrm{in}}_i\big],
\label{eq:gate}
\end{equation}
where $h_i$ is the mask of unobserved tokens (Eq.~\ref{eq:halluc}), computed in the input branch, and $g^{\mathrm{par}}_i$ and $g^{\mathrm{in}}_i$ are the grounding scores of token $i$ (Eq.~\ref{eq:grounding}) at layer $\ell^{*}$, computed over the donor tokens in the parallel branch and over the input-video tokens in the input branch, respectively. For geometry-conditioned models, the point-cloud render tokens, identical in both branches, are excluded from both scores.

Finally, we route only the selected tokens. At each denoising step $\tau$ and in each self-attention layer, we compute the attention outputs of the target tokens in both branches (Eq.~\ref{eq:attn_out}), and combine them according to the routing mask:
\begin{equation}
\tilde{O}_i = \big(1 - r^{\tau+1}_i\big)\, O^{\mathrm{in}}_i + r^{\tau+1}_i\, O^{\mathrm{par}}_i,
\label{eq:routing}
\end{equation}
where $O^{\mathrm{in}}_i$ and $O^{\mathrm{par}}_i$ are the attention outputs of target token $i$ in the input branch and in the parallel branch, respectively, and $r^{\tau+1}$ is the routing mask (Eq.~\ref{eq:gate}) computed at the preceding denoising step, with $r^{T+1} = 0$. The mask of the preceding step is used since the mask of step $\tau$ is computed at layer $\ell^{*}$, and is not yet available in earlier layers.

The routed output $\tilde{O}$ replaces the attention outputs of the target tokens in both branches. Routed tokens are thus conditioned on the donor, and all other tokens on the input video, as in the unmodified model. Since both branches continue from the same routed output, their target tokens are identical throughout the network, and they produce the same prediction $\hat{u}^{\tau}$, which we take from the input branch. The parallel branch is a standard forward pass of the frozen model, and Eq.~\ref{eq:routing} is the only operation added to the network. With classifier-free guidance, the routing mask is computed in the conditional pass and applied in both passes.

\subsection{Multi-View Generation}
\label{sec:multiview}

We generalize cross-view attention routing to $M > 2$ views by generating them sequentially, where the first view comes from the unmodified model (Eq.~\ref{eq:denoise}), and each subsequent view takes one previously generated view as its donor. The order of generation and the donor of each view determine how the unobserved content propagates, and we define both from the distances between the trajectories.

Specifically, we represent each trajectory $\Pi_m$ by its endpoint camera, with rotation $R_m$ and position $t_m$, and define the distance between two trajectories as:
\begin{equation}
\mathrm{dist}(m, n) = \frac{\lVert t_m - t_n \rVert}{\bar{t}} + \frac{\angle(R_m, R_n)}{\bar{\alpha}},
\label{eq:cam_dist}
\end{equation}
where $\angle(R_m, R_n) = \arccos\big((\mathrm{tr}(R_m^{\top} R_n) - 1)/2\big)$ is the geodesic angle between the two rotations, and $\bar{t}$ and $\bar{\alpha}$ are the means of the two terms over all pairs, which bring them to a common scale. A term whose mean is zero is omitted.

Concretely, the first view is generated along the trajectory with the smallest total distance to all others, $m^{*} = \argmin\nolimits_{m} \sum\nolimits_{n=1}^{M} \mathrm{dist}(m, n)$. The remaining views are generated in ascending order of $\mathrm{dist}(m^{*}, m)$, and we index the views in this order, such that $V_1$ is the view generated by the unmodified model. Each view $V_m$ with $m > 1$ takes as its donor the closest previously generated view, $V_{p(m)}$ with $p(m) = \arg\min_{n < m} \mathrm{dist}(m, n)$, and is generated as described in Secs.~\ref{sec:grounding} and~\ref{sec:routing} for the pair $(V_{p(m)}, V_m)$. Each view thus requires a single donor, and the cost of generating it does not depend on $M$.

\section{Experiments}
\label{sec:experiments}

We first analyze the attention of the backbones (Sec.~\ref{sec:attention}). We then compare against baselines (Sec.~\ref{sec:comparisons}), apply the generated views to 4D reconstruction (Sec.~\ref{sec:recon4d}), ablate our design choices (Sec.~\ref{sec:ablations}) and discuss limitations (Sec.~\ref{sec:limitations}). Additional results, comparisons, ablations and implementation details are in Secs.~\ref{sec:supp_details}--\ref{sec:failure_cases}.

\smallskip
\noindent \textbf{Evaluation Setup.}
We apply \method to three backbones from two model families. ReCamMaster~\cite{bai2025recammaster} and Vista4D~\cite{lin2026vista4d} are built on Wan2.1-T2V-1.3B and Wan2.1-T2V-14B~\cite{wan2025wan}, respectively, and AnyView~\cite{van2026anyview} is built on Cosmos-Predict2-2B~\cite{cosmos-predict2-2025}. We use the same configuration for all backbones, except for the layer $\ell^{*}$. For ReCamMaster and Vista4D, we evaluate on 100 in-the-wild videos from DAVIS~\cite{pont20172017} and HumanVid~\cite{wang2024humanvid}, along three pairs of target trajectories per video and, for 50 of the videos, three sets of four trajectories. For AnyView, we use AnyViewBench~\cite{van2026anyview}, which spans driving, robotic manipulation and egocentric scenes, with the same numbers of scenes and trajectories. For all methods, the views of a scene are generated from the same initial noise.

\begin{figure}[t]
\centering
\definecolor{attnblue}{RGB}{38,107,178}
\definecolor{attnorange}{RGB}{232,119,34}
\newcommand{\attnlab}[1]{\scriptsize\strut #1}
\newcommand{\attnimg}[2]{\includegraphics[width=#1\linewidth]{images/attention/#2}}
\newcommand{\attntok}[4]{\node[#1, fill=#2, draw=white, line width=0.5pt, inner sep=0pt, minimum size=4.6pt] at (#3,#4) {};}
\newcommand{\attnpeak}[4]{%
  \node[#1, draw=white, line width=2.0pt, inner sep=0pt, minimum size=6.0pt] at (#3,#4) {};
  \node[#1, draw=#2, line width=1.0pt, inner sep=0pt, minimum size=6.0pt] at (#3,#4) {};}
\newcommand{\attntrue}[2]{%
  \draw[white, line width=1.2pt, line cap=round] (#1,#2) ++(-1.1pt,-1.1pt) -- ++(2.2pt,2.2pt) (#1,#2) ++(-1.1pt,1.1pt) -- ++(2.2pt,-2.2pt);
  \draw[black, line width=0.45pt, line cap=round] (#1,#2) ++(-1.1pt,-1.1pt) -- ++(2.2pt,2.2pt) (#1,#2) ++(-1.1pt,1.1pt) -- ++(2.2pt,-2.2pt);}
\DeclareRobustCommand{\attnsymtok}{\tikz[baseline=-0.55ex]{\node[circle, fill=black!55, inner sep=0pt, minimum size=4.6pt] at (0,0) {}; \node[rectangle, fill=black!55, inner sep=0pt, minimum size=4.6pt] at (6.6pt,0) {};}}
\DeclareRobustCommand{\attnsympeak}{\tikz[baseline=-0.55ex]{\node[circle, draw=black!55, line width=1.0pt, inner sep=0pt, minimum size=6.0pt] at (0,0) {}; \node[rectangle, draw=black!55, line width=1.0pt, inner sep=0pt, minimum size=6.0pt] at (8.8pt,0) {};}}
\DeclareRobustCommand{\attnsymtrue}{\tikz[baseline=-0.55ex]{\draw[black, line width=0.45pt, line cap=round] (-1.1pt,-1.1pt) -- (1.1pt,1.1pt) (-1.1pt,1.1pt) -- (1.1pt,-1.1pt);}}
\begin{tikzpicture}[x=\linewidth, y=\linewidth, every node/.style={inner sep=0pt, outer sep=0pt}]
  \node[anchor=north west] at (0.0000,0.0000) {\attnimg{0.2470}{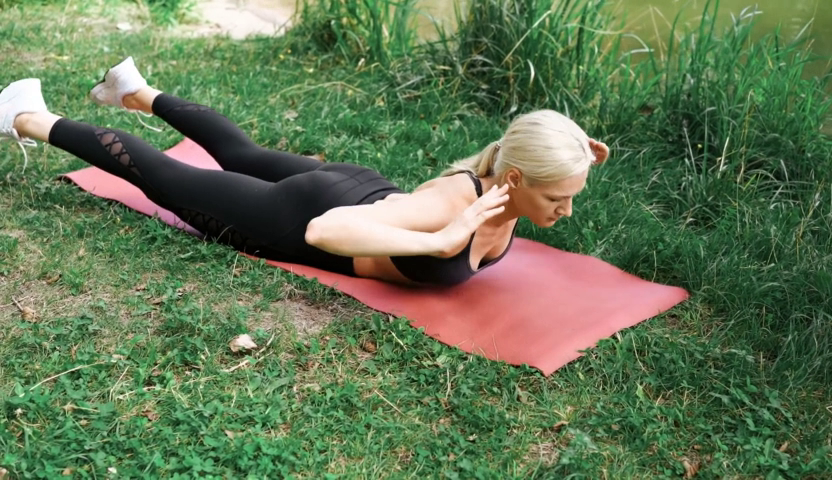}};
  \node[anchor=north] at (0.1235,-0.1454) {\attnlab{Input}};
  \node[anchor=north west] at (0.2510,0.0000) {\attnimg{0.2470}{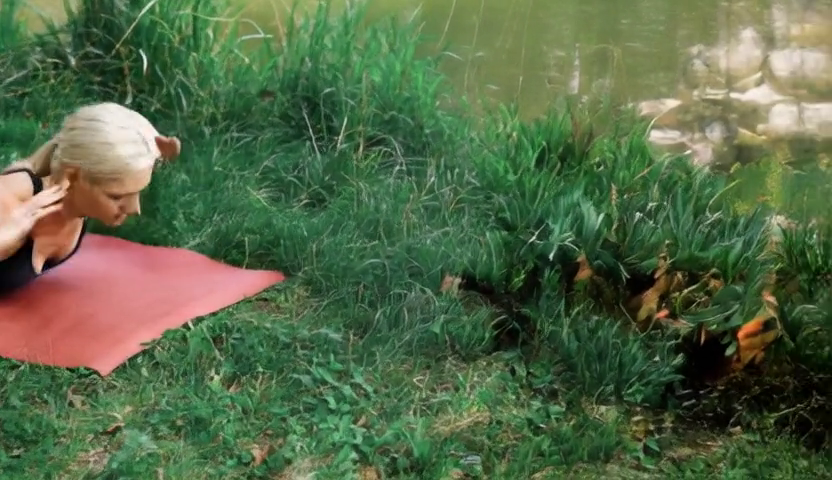}};
  \node[anchor=north] at (0.3745,-0.1454) {\attnlab{View 2}};
  \node[anchor=north west] at (0.5020,0.0000) {\attnimg{0.2470}{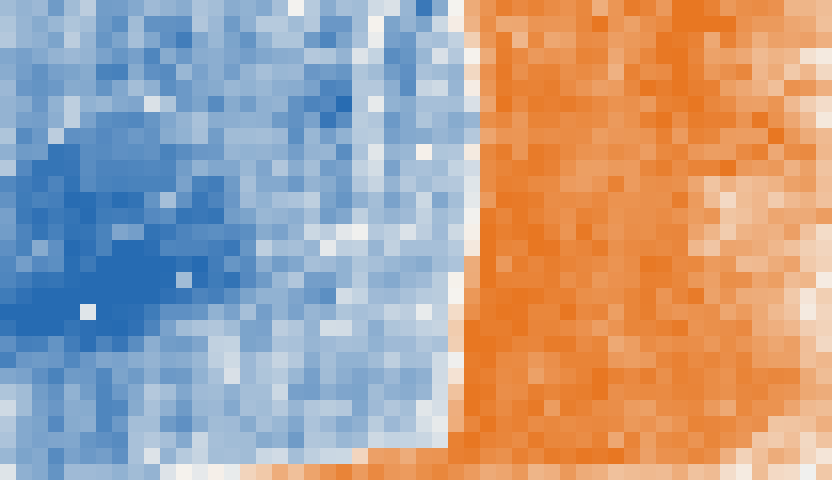}};
  \node[anchor=north] at (0.6255,-0.1454) {\attnlab{Grounding score}};
  \node[anchor=north west] at (0.7530,0.0000) {\attnimg{0.2470}{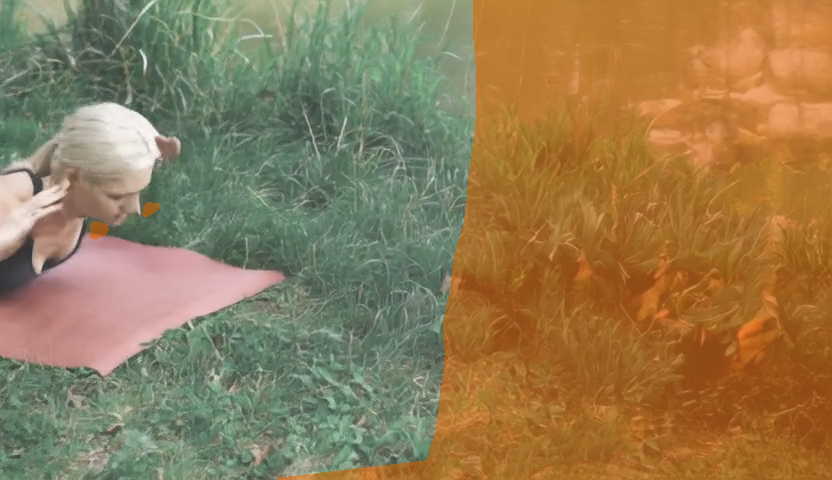}};
  \node[anchor=north] at (0.8765,-0.1454) {\attnlab{Unobserved region}};
  \node[anchor=north west] (v2g) at (0.0000,-0.1924) {\attnimg{0.3307}{recam_view2.png}};
  \node[anchor=north] at (0.1653,-0.3862) {\attnlab{View 2}};
  \node[anchor=north west] (ing) at (0.3347,-0.1924) {\attnimg{0.3307}{input.png}};
  \node[anchor=north] at (0.5000,-0.3862) {\attnlab{Input}};
  \node[anchor=north west] (dong) at (0.6693,-0.1924) {\attnimg{0.3307}{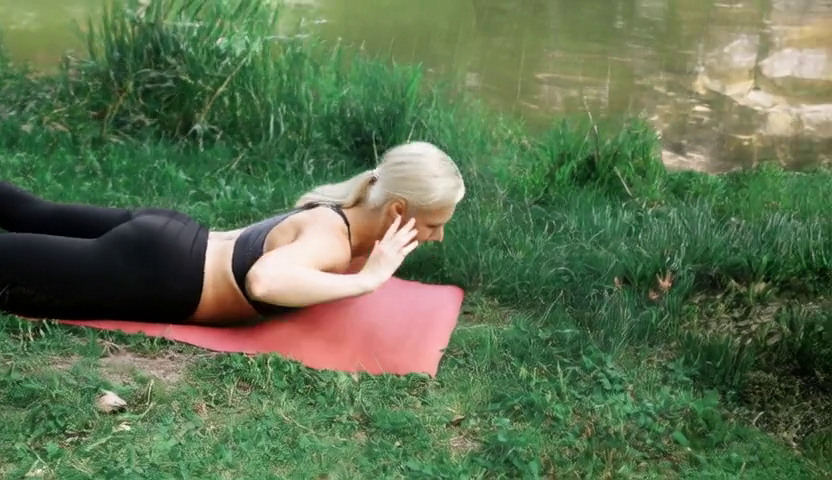}};
  \node[anchor=north] at (0.8347,-0.3862) {\attnlab{Donor (view 1)}};
  \begin{scope}[shift={(v2g.north west)}, x=0.00039748\linewidth, y=-0.00039748\linewidth]
    \attntok{circle}{attnblue}{72}{200}   %
    \attntok{rectangle}{attnblue}{136}{376}   %
    \attntok{circle}{attnorange}{488}{184}   %
    \attntok{rectangle}{attnorange}{616}{40}   %
  \end{scope}
  \begin{scope}[shift={(ing.north west)}, x=0.00039748\linewidth, y=-0.00039748\linewidth]
    \attnpeak{circle}{attnblue}{504}{200}  \attntrue{504}{200}
    \attnpeak{rectangle}{attnblue}{568}{376}  \attntrue{568}{376}
  \end{scope}
  \begin{scope}[shift={(dong.north west)}, x=0.00039748\linewidth, y=-0.00039748\linewidth]
    \attnpeak{circle}{attnorange}{536}{200}  \attntrue{536}{200}
    \attnpeak{rectangle}{attnorange}{568}{72}  \attntrue{568}{72}
  \end{scope}
  \node[anchor=north] at (0.5,-0.4202) {\attnlab{(a) ReCamMaster}};
  \node[anchor=north west] at (0.0000,-0.4722) {\attnimg{0.2470}{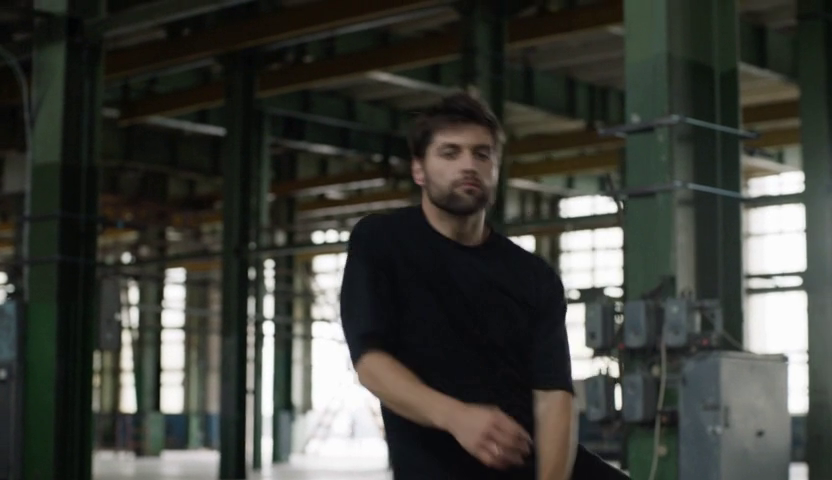}};
  \node[anchor=north] at (0.1235,-0.6176) {\attnlab{Input}};
  \node[anchor=north west] at (0.2510,-0.4722) {\attnimg{0.2470}{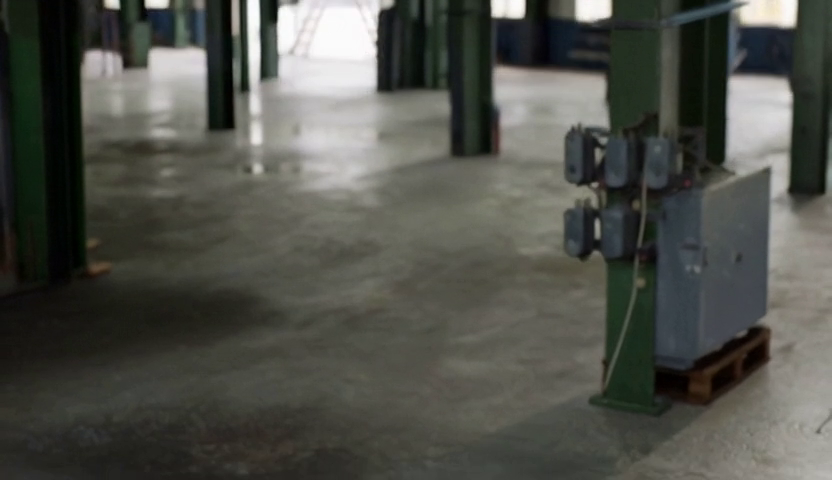}};
  \node[anchor=north] at (0.3745,-0.6176) {\attnlab{View 2}};
  \node[anchor=north west] at (0.5020,-0.4722) {\attnimg{0.2470}{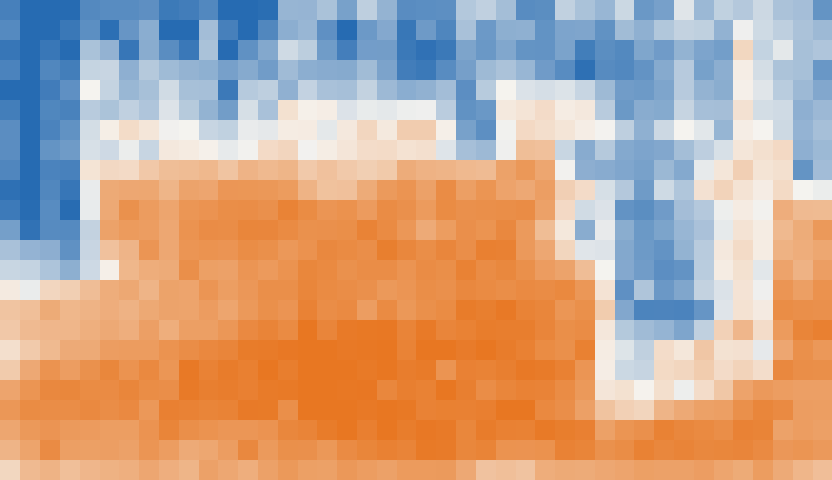}};
  \node[anchor=north] at (0.6255,-0.6176) {\attnlab{Grounding score}};
  \node[anchor=north west] at (0.7530,-0.4722) {\attnimg{0.2470}{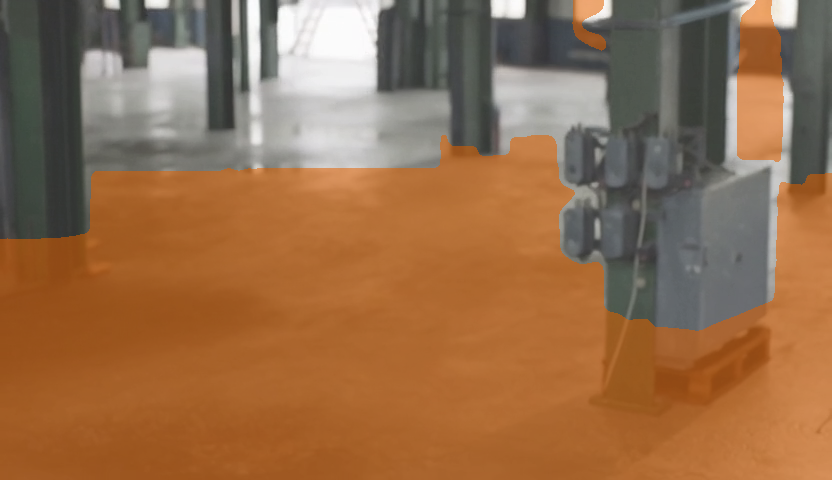}};
  \node[anchor=north] at (0.8765,-0.6176) {\attnlab{Unobserved region}};
  \node[anchor=north west] (v2h) at (0.0000,-0.6646) {\attnimg{0.3307}{hall_view2.png}};
  \node[anchor=north] at (0.1653,-0.8584) {\attnlab{View 2}};
  \node[anchor=north west] (inh) at (0.3347,-0.6646) {\attnimg{0.3307}{hall_input.png}};
  \node[anchor=north] at (0.5000,-0.8584) {\attnlab{Input}};
  \node[anchor=north west] (donh) at (0.6693,-0.6646) {\attnimg{0.3307}{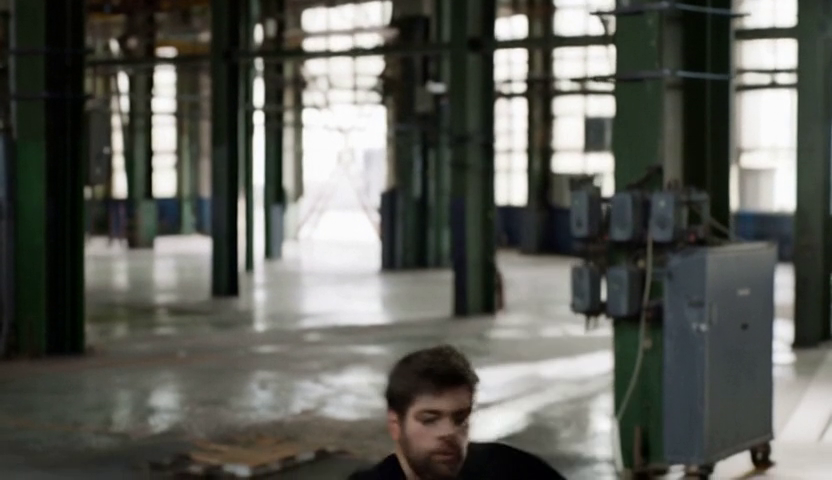}};
  \node[anchor=north] at (0.8347,-0.8584) {\attnlab{Donor (view 1)}};
  \begin{scope}[shift={(v2h.north west)}, x=0.00039748\linewidth, y=-0.00039748\linewidth]
    \attntok{circle}{attnblue}{644}{131}   %
    \attntok{rectangle}{attnblue}{50}{111}   %
    \attntok{circle}{attnorange}{624}{329}   %
    \attntok{rectangle}{attnorange}{466}{191}   %
  \end{scope}
  \begin{scope}[shift={(inh.north west)}, x=0.00039748\linewidth, y=-0.00039748\linewidth]
    \attnpeak{circle}{attnblue}{664}{290}  \attntrue{655}{298}
    \attnpeak{rectangle}{attnblue}{69}{369}  \attntrue{63}{376}
  \end{scope}
  \begin{scope}[shift={(donh.north west)}, x=0.00039748\linewidth, y=-0.00039748\linewidth]
    \attnpeak{circle}{attnorange}{624}{389}  \attntrue{626}{390}
    \attnpeak{rectangle}{attnorange}{466}{329}  \attntrue{466}{332}
  \end{scope}
  \node[anchor=north] at (0.5,-0.8924) {\attnlab{(b) Vista4D}};
  \begin{scope}[shift={(0.5,-0.9624)}, x=1pt, y=1pt]
    \node[circle, fill=black!55, draw=white, line width=0.5pt, minimum size=4.6pt] at (-101.0,0) {};
    \node[rectangle, fill=black!55, draw=white, line width=0.5pt, minimum size=4.6pt] at (-94.4,0) {};
    \node[anchor=west] at (-89.1,0) {\attnlab{Token of view 2}};
    \node[circle, draw=black!55, line width=1.0pt, minimum size=6.0pt] at (-28.2,0) {};
    \node[rectangle, draw=black!55, line width=1.0pt, minimum size=6.0pt] at (-20.2,0) {};
    \node[anchor=west] at (-14.2,0) {\attnlab{Attention peak}};
    \attntrue{40.6}{0}
    \node[anchor=west] at (45.6,0) {\attnlab{Corresponding point}};
  \end{scope}
\end{tikzpicture}
    \vspace{-6mm}
\caption{\textbf{Attention analysis.} For views generated with the unmodified ReCamMaster (a) and Vista4D (b), the top rows show the input video, the view, its grounding score and its unobserved region, computed with Pi3X~\cite{wang2026pi3permutationequivariantvisualgeometry}. The grounding score is \textcolor{attnorange}{low} in the unobserved region. For \textcolor{attnblue}{observed} and \textcolor{attnorange}{co-revealed} tokens (bottom rows, \attnsymtok), we mark the attention peak (\attnsympeak) and the corresponding point (\attnsymtrue), over the input video and the donor, respectively. For the marked tokens, the peak matches the corresponding point.}
\vspace{-6mm}

\label{fig:attention}
\end{figure}

\smallskip
\noindent \textbf{Baselines.}
We compare against two groups of methods. The first group generates each view independently, and includes the unmodified backbones, TrajectoryCrafter~\cite{yu2025trajectorycrafter} and the training-free FreeOrbit4D~\cite{cao2026freeorbit4d}. The second group enforces consistency across views through explicit geometry. ChronosObserver~\cite{wang2025chronosobserver}, which builds on TrajectoryCrafter, and Zero4D~\cite{park2026zero4d} are training-free and couple fixed target viewpoints through depth-based warping. As neither has released code, we reimplement both and adapt them to moving trajectories. \seqname is the explicit-geometry counterpart of \method on the same backbone, constructed from the dynamic scene expansion of Vista4D, in which each generated view is added to the 4D point cloud before the next view is generated. We evaluate it on its own and with \method applied on top of it. Methods trained on multi-view video data~\cite{xu2026camerasquad, fu2026plenoptic} have not released model weights, and are not included. A comparison with Memory-V2V~\cite{lee2026memory} is provided in Sec.~\ref{sec:supp_comp}.

\smallskip
\noindent \textbf{Evaluation Metrics.}
We evaluate along four axes, namely view consistency, fidelity to the input video, camera accuracy and visual quality. For view consistency, we compute dense correspondences between pairs of views with RoMa~v2~\cite{edstedt2026roma}, and report the ratio of matched pixels (Mat.~Ratio) and the number of matches (Mat.~Pix.~(K))~\cite{bai2025syncammaster, fiebelman2026mv}, and MEt3R~\cite{asim2025met3r}, a pose-free consistency metric. Since \method targets unobserved content, we additionally report Mat.~Ratio in \emph{co-revealed} regions, visible in both views of a pair but not in the input video at the same frame, obtained from a joint Pi3X reconstruction~\cite{wang2026pi3permutationequivariantvisualgeometry}, independently of our gate. All methods are scored on the same co-revealed regions. For fidelity, we report Mat.~Ratio between each generated view and the input video, over the observed regions. For camera accuracy, we report the rotation and translation errors (RotErr and TransErr)~\cite{he2025cameractrl} of the poses estimated with Pi3X against the target trajectory. For visual quality, we report VBench's imaging quality, aesthetic quality and motion smoothness~\cite{huang2024vbench}, and their mean for AnyView.

\subsection{Attention Analysis}
\label{sec:attention}

\begin{table}[t]
\centering
\caption{\textbf{Attention correspondences.} We report the rate at which the attention peak of a target token lies within two tokens of its corresponding point, for observed (Obs.) and co-revealed (Co-rev.) tokens over the input video and the donor, compared against a uniformly random token (Chance). Every rate exceeds chance by more than an order of magnitude.}
\label{tab:attention}
    \vspace{-2mm}

\setlength{\tabcolsep}{5pt}
\resizebox{\linewidth}{!}{%
\begin{tabular}{l c | ccc}
\toprule
Backbone & Chance & Obs.~$\rightarrow$~Input & Obs.~$\rightarrow$~Donor & Co-rev.~$\rightarrow$~Donor \\
\midrule
ReCamMaster & 1.4\% & 76\% & 72\% & 44\% \\
Vista4D & 2.2\% & 89\% & 88\% & 57\% \\
\bottomrule
\end{tabular}%
}
    \vspace{-6mm}

\end{table}

\begin{table*}[t]
\centering
\caption{\textbf{Quantitative comparison with two and four views.} We compare \method, applied to ReCamMaster, Vista4D and \seqname, against single-trajectory methods and methods that enforce consistency through explicit geometry. Mat.~Ratio~(co-rev.) is computed in co-revealed regions, which are visible in both views but not in the input video. With four views, view consistency is averaged over all pairs of views, and the other metrics are in Tab.~\ref{tab:m4}. Camsistency yields the most consistent views, with fidelity, camera accuracy and visual quality close to the unmodified models. Best three per column: \legendfirst, \legendsecond{}, \legendthird. $\dagger$: our reimplementation.}
\label{tab:m2}
\vspace{-3mm}

\setlength{\tabcolsep}{3.5pt}
\resizebox{\textwidth}{!}{%
\begin{tabular}{l cccc | c | cc | ccc | cccc}
\toprule
 & \multicolumn{10}{c|}{Two views} & \multicolumn{4}{c}{Four views} \\
\cmidrule(lr){2-11}\cmidrule(l){12-15}
 & \multicolumn{4}{c|}{View Consistency} & Fidelity & \multicolumn{2}{c|}{Camera Accuracy} & \multicolumn{3}{c|}{Visual Quality} & \multicolumn{4}{c}{View Consistency} \\
\cmidrule(r){2-15}
Method & \makecell[b]{Mat.~Ratio\\(co-rev.)~$\uparrow$} & Mat.~Ratio $\uparrow$ & \makecell[b]{Mat.~Pix.\\(K)~$\uparrow$} & MEt3R $\downarrow$ & Mat.~Ratio $\uparrow$ & RotErr $\downarrow$ & TransErr $\downarrow$ & Imaging $\uparrow$ & Aesthetic $\uparrow$ & Smoothness $\uparrow$ & \makecell[b]{Mat.~Ratio\\(co-rev.)~$\uparrow$} & Mat.~Ratio $\uparrow$ & \makecell[b]{Mat.~Pix.\\(K)~$\uparrow$} & MEt3R $\downarrow$ \\
\midrule
TrajectoryCrafter & 0.217 & 0.418 & 354.1 & 0.297 & 0.569 & 6.26 & 0.307 & 0.628 & 0.500 & 0.966 & 0.162 & 0.352 & 297.4 & 0.316 \\
FreeOrbit4D & 0.109 & 0.301 & 240.1 & 0.328 & 0.379 & 6.28 & 0.388 & 0.670 & 0.509 & 0.972 & 0.093 & 0.232 & 181.1 & 0.383 \\
ChronosObserver$^\dagger$ & 0.488 & 0.523 & 462.0 & 0.220 & 0.569 & 6.77 & 0.368 & 0.608 & 0.500 & 0.963 & 0.438 & 0.410 & 353.1 & 0.281 \\
Zero4D$^\dagger$ & 0.176 & 0.407 & 368.4 & 0.367 & 0.470 & 8.57 & 0.495 & 0.682 & 0.433 & 0.952 & 0.299 & 0.400 & 373.9 & 0.342 \\
ReCamMaster & 0.234 & 0.476 & 417.0 & 0.214 & 0.617 & 4.75 & \first{0.251} & 0.657 & \first{0.523} & \first{0.979} & 0.236 & 0.430 & 381.6 & 0.235 \\
\quad + \textbf{\method} (Ours) & \first{0.646} & \first{0.594} & \first{544.6} & \first{0.168} & 0.609 & 5.35 & 0.292 & 0.656 & \second{0.522} & \first{0.979} & \first{0.584} & \first{0.517} & \first{474.6} & \first{0.202} \\
Vista4D & 0.316 & 0.515 & 462.5 & 0.208 & \first{0.670} & \third{4.64} & \second{0.273} & \first{0.686} & \third{0.513} & \third{0.977} & 0.289 & 0.470 & 424.9 & 0.218 \\
\quad + \textbf{\method} (Ours) & \third{0.532} & \second{0.551} & \second{500.5} & \second{0.191} & \second{0.665} & 4.67 & 0.281 & \first{0.686} & \third{0.513} & \third{0.977} & \third{0.481} & \second{0.497} & \second{454.6} & \second{0.205} \\
\seqname & 0.494 & 0.531 & 476.9 & 0.202 & \third{0.663} & \first{4.57} & \third{0.276} & \third{0.685} & \third{0.513} & \third{0.977} & 0.439 & 0.477 & 430.3 & 0.216 \\
\quad + \textbf{\method} (Ours) & \second{0.572} & \second{0.551} & \third{499.8} & \third{0.194} & 0.662 & \second{4.62} & 0.280 & \third{0.685} & 0.512 & \third{0.977} & \second{0.539} & \third{0.494} & \third{450.3} & \third{0.211} \\
\bottomrule
\end{tabular}%
}
    \vspace{-5mm}

\end{table*}

The grounding gate and cross-view attention routing rely on two properties of the attention of camera-controlled models. We verify both on ReCamMaster and Vista4D, at the layer $\ell^{*}$ of each model, selected on held-out videos.

\smallskip
\noindent \textbf{Grounding Score.}
We first measure the AUROC of the grounding score as a per-token classifier of the unobserved regions, obtained from the Pi3X reconstruction. It reaches 0.93 on ReCamMaster and 0.94 on Vista4D, and the score is low in the unobserved region (Fig.~\ref{fig:attention}, top). For Vista4D, the attention to the input-video tokens alone reaches an AUROC of 0.91, indicating that the separation does not rely on the point-cloud render.

\smallskip
\noindent \textbf{Attention Correspondences.}
We then compare the attention peak of a target token with its corresponding point in the Pi3X reconstruction. As shown in Tab.~\ref{tab:attention}, observed tokens attend to their corresponding point in the input video in most cases (76\% on ReCamMaster and 89\% on Vista4D), and, in the parallel branch, to their corresponding point in the donor (72\% and 88\%), consistent with the model re-rendering the donor along the target trajectory. Co-revealed tokens, which have no counterpart in the input video, attend to their corresponding point in the donor at a rate more than an order of magnitude above chance (44\% and 57\%). The parallel branch can thus obtain the content of co-revealed tokens from the corresponding location in the donor, without any explicit correspondence (Fig.~\ref{fig:attention}, bottom).

\subsection{Comparison to Baselines}
\label{sec:comparisons}

\begin{table}[t]
\centering
\caption{\textbf{Evaluation on AnyViewBench.} We apply \method to AnyView~\cite{van2026anyview} with two ($M{=}2$) and four ($M{=}4$) views. VBench is the mean of the imaging quality, aesthetic quality and motion smoothness scores. Best results are highlighted in bold.}
\label{tab:anyview}
\vspace{-2mm}

\setlength{\tabcolsep}{2.5pt}
\resizebox{\linewidth}{!}{%
\begin{tabular}{ll cccc | c | cc | c}
\toprule
 & & \multicolumn{4}{c|}{View Consistency} & Fidelity & \multicolumn{2}{c|}{Camera Accuracy} & Quality \\
\cmidrule(r){3-10}
 & & Mat.~Ratio & Mat.~Ratio & Mat.~Pix. & MEt3R & Mat.~Ratio & RotErr & TransErr & VBench \\
 & Method & (co-rev.) $\uparrow$ & $\uparrow$ & (K) $\uparrow$ & $\downarrow$ & $\uparrow$ & $\downarrow$ & $\downarrow$ & $\uparrow$ \\
\midrule
\multirow{2}{*}{\rotatebox[origin=c]{90}{$M{=}2$}} & AnyView & 0.474 & 0.505 & 415.0 & 0.293 & 0.322 & \textbf{6.36} & 1.792 & \textbf{0.670} \\
 & \quad + \textbf{\method} (Ours) & \textbf{0.689} & \textbf{0.662} & \textbf{608.9} & \textbf{0.204} & \textbf{0.330} & 6.99 & \textbf{1.610} & \textbf{0.670} \\
\midrule
\multirow{2}{*}{\rotatebox[origin=c]{90}{$M{=}4$}} & AnyView & 0.526 & 0.494 & 422.2 & 0.273 & \textbf{0.315} & \textbf{5.85} & 1.923 & 0.669 \\
 & \quad + \textbf{\method} (Ours) & \textbf{0.683} & \textbf{0.624} & \textbf{571.0} & \textbf{0.203} & 0.309 & 6.50 & \textbf{1.725} & \textbf{0.670} \\
\bottomrule
\end{tabular}%
}
    \vspace{-2mm}

\end{table}

\begin{figure}[t]
    \centering
    \includegraphics[width=\linewidth]{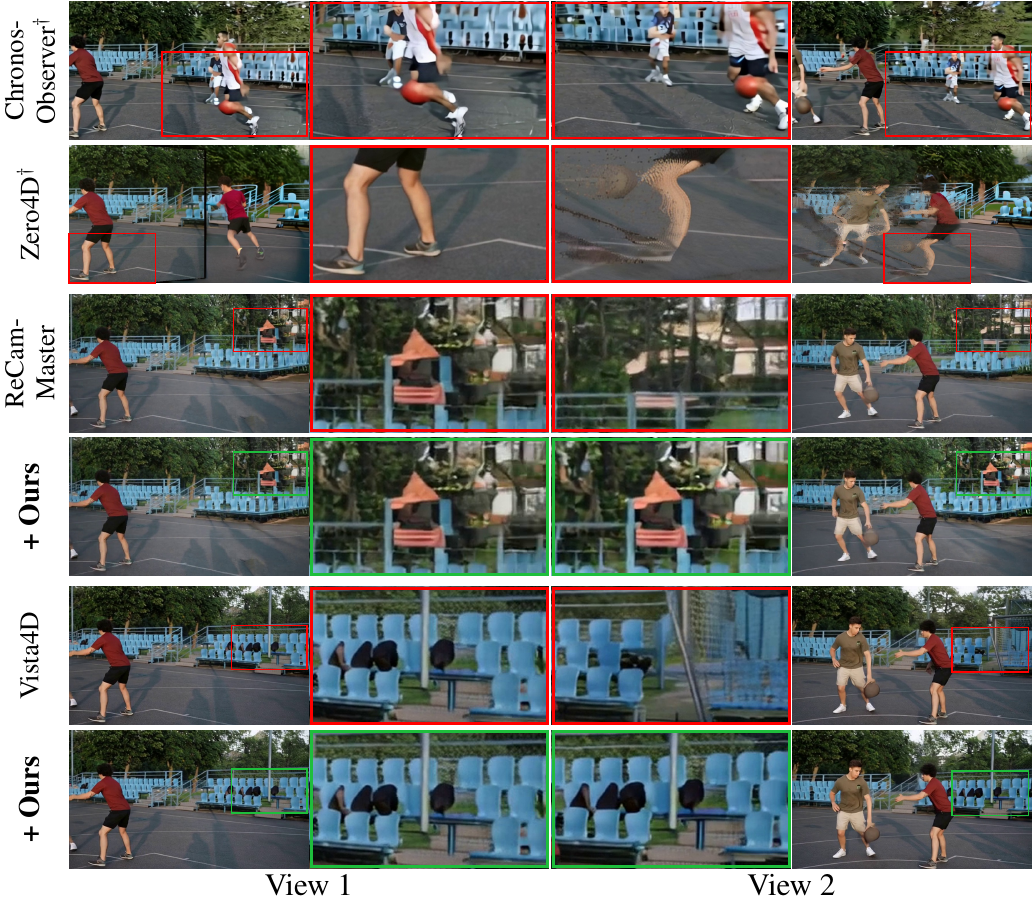}
    \vspace{-6mm}
    \caption{\textbf{Qualitative comparison with two views.} For each method, we show two views of a video at the same frame (outer columns), with the marked region of each view enlarged next to it (inner columns). As highlighted by the \textcolor{red}{red boxes}, ReCamMaster and Vista4D generate different content in the two views, such as the structure behind the court and the pole in front of the bleachers, while ChronosObserver and Zero4D distort the subjects and exhibit visual artifacts. With \method (\textcolor[RGB]{24,152,48}{green boxes}), the two views are consistent in the unobserved regions, on the ReCamMaster and Vista4D backbones. $\dagger$: our reimplementation.
    }
    \label{fig:qual_m2}
    \vspace{-6mm}

\end{figure}

Tab.~\ref{tab:m2} reports the in-the-wild results with two and four views, and Tab.~\ref{tab:anyview} those on AnyViewBench. \method improves all view-consistency metrics of every model it is applied to, with both two and four views, and ReCamMaster with \method yields the most consistent views on the in-the-wild videos. With two views, Mat.~Ratio of ReCamMaster rises by 1.2$\times$ over the full image, and by 2.8$\times$ in the co-revealed regions (from 0.234 to 0.646). ChronosObserver and Zero4D, which warp with monocular depth, are less consistent than every model with \method across all view-consistency metrics. Vista4D with \method is more consistent than \seqname in every view-consistency metric. Applying \method on top of \seqname improves all of its view-consistency metrics as well. With four views, \method also substantially improves the consistency  (from 0.236 to 0.584 in co-revealed regions for ReCamMaster). This holds even for pairs in which neither view is the other's donor (from 0.188 to 0.499), although each view is aligned only with its donor. Fidelity and visual quality remain close to those of the unmodified models. The camera errors are nearly unchanged for Vista4D and \seqname, and increase slightly for ReCamMaster and, in rotation, for AnyView. Per video, these camera-error changes are smaller than the seed-to-seed variation of the unmodified models, and the errors with \method remain lower than those of methods on other backbones. The seed and per-pair comparisons are in Sec.~\ref{sec:supp_results}.

A qualitative comparison with two views is shown in Fig.~\ref{fig:qual_m2}. ReCamMaster and Vista4D generate different content in the two views, while ChronosObserver and Zero4D distort the subjects and exhibit visual artifacts. With \method, the unobserved content is consistent between the two views, on both backbones. Comparisons with all methods and on more videos are in Sec.~\ref{sec:supp_comp}.

\subsection{4D Reconstruction}
\label{sec:recon4d}

\begin{table}[t]
\centering
\caption{\textbf{4D reconstruction.} We reconstruct each scene with 4DGS~\cite{wu20244d} from the input video and all generated views but one, and report the quality of the held-out view rendered from the reconstruction, in co-revealed regions and over the full image. Best three per column: \legendfirst, \legendsecond{}, \legendthird. $\dagger$: our reimplementation.}
\label{tab:recon4d}
\vspace{-2mm}
\setlength{\tabcolsep}{3pt}
\resizebox{\linewidth}{!}{%
\begin{tabular}{l ccc | ccc}
\toprule
 & \multicolumn{3}{c|}{Co-Revealed Regions} & \multicolumn{3}{c}{Full Image} \\
\cmidrule(r){2-7}
Method & PSNR $\uparrow$ & SSIM $\uparrow$ & LPIPS $\downarrow$ & PSNR $\uparrow$ & SSIM $\uparrow$ & LPIPS $\downarrow$ \\
\midrule
TrajectoryCrafter & 15.94 & 0.430 & 0.507 & 15.17 & 0.457 & 0.509 \\
FreeOrbit4D & 12.15 & 0.326 & 0.616 & 11.43 & 0.293 & 0.618 \\
ChronosObserver$^\dagger$ & 17.90 & \second{0.535} & 0.418 & 15.63 & 0.482 & 0.484 \\
Zero4D$^\dagger$ & 17.86 & 0.515 & 0.523 & 15.17 & 0.452 & 0.550 \\
ReCamMaster & 18.71 & 0.478 & 0.450 & 16.31 & 0.475 & 0.468 \\
\quad + \textbf{\method} (Ours) & \first{22.94} & \first{0.601} & \first{0.302} & \first{17.66} & \first{0.522} & 0.419 \\
Vista4D & 17.92 & 0.429 & 0.452 & 16.46 & 0.480 & 0.419 \\
\quad + \textbf{\method} (Ours) & \third{19.74} & 0.486 & 0.412 & \second{16.65} & \second{0.485} & \first{0.412} \\
\seqname & 19.61 & 0.498 & \third{0.399} & 16.34 & 0.475 & \third{0.417} \\
\quad + \textbf{\method} (Ours) & \second{20.80} & \third{0.526} & \second{0.381} & \third{16.62} & \third{0.484} & \second{0.413} \\
\bottomrule
\end{tabular}%
}
\vspace{-2mm}

\end{table}

We further evaluate the consistency of the generated views through 4D reconstruction. For each set of four generated views, we hold out one view at a time, reconstruct the scene with 4D Gaussian Splatting (4DGS)~\cite{wu20244d} from the input video and the remaining views, and render the held-out view from the reconstruction. The quality of this render reflects how well the remaining views predict the held-out one. Tab.~\ref{tab:recon4d} reports its PSNR, SSIM~\cite{wang2004image} and LPIPS~\cite{zhang2018unreasonable}, in the co-revealed regions and over the full image, on 10 in-the-wild videos with two sets of four trajectories each. \method improves all metrics for every model, and a model with \method achieves the best result in every column. The improvement is most pronounced in the co-revealed regions, where the PSNR of ReCamMaster rises by 4.2~dB (from 18.71 to 22.94), indicating that the consistency gained in these regions transfers to the reconstruction.

\subsection{Ablation Study}
\label{sec:ablations}

\begin{table}[t]
\centering
\caption{\textbf{Grounding gate ablations.} We ablate the grounding gate on ReCamMaster with two views. The Observed Regions columns compare view 2 of each variant with that of the unmodified model, over the pixels visible in the input video. Our gate yields the most consistent views. Best in bold.}

\label{tab:ablations_gate}
\vspace{-3mm}
\setlength{\tabcolsep}{2.5pt}
\resizebox{\linewidth}{!}{%
\begin{tabular}{l cccc | cc}
\toprule
 & \multicolumn{4}{c|}{View Consistency} & \multicolumn{2}{c}{Observed Regions} \\
\cmidrule(r){2-7}
 & Mat.~Ratio & Mat.~Ratio & Mat.~Pix. & MEt3R & LPIPS & PSNR \\
Method & (co-rev.) $\uparrow$ & $\uparrow$ & (K) $\uparrow$ & $\downarrow$ & $\downarrow$ & $\uparrow$ \\
\midrule
Random Gate & 0.492 & 0.576 & 515.3 & 0.157 & 0.212 & 19.82 \\
Pose-Only Gate & 0.584 & 0.619 & 563.5 & 0.143 & 0.205 & 19.99 \\
Geometry Gate & 0.557 & 0.605 & 554.7 & 0.147 & 0.183 & 21.34 \\
Fixed Threshold & 0.532 & 0.590 & 534.9 & 0.154 & \textbf{0.138} & \textbf{23.42} \\
\textbf{\method} (Ours) & \textbf{0.634} & \textbf{0.651} & \textbf{607.5} & \textbf{0.131} & 0.185 & 21.23 \\
\bottomrule
\end{tabular}%
}
\vspace{-2mm}

\end{table}

\begin{table}[t]
\centering
\caption{\textbf{Routing ablations.} We ablate the routing on ReCamMaster with two views, comparing our hard routing with Soft Routing, a joint softmax over the input video and the donor as in extended attention~\cite{khachatryan2023text2video, tewel2024training}. Both are applied to all tokens (All) or to those selected by our gate (Ours). Routing all tokens is more consistent but changes the observed regions, which our gate keeps closer to those of the unmodified model. Best per mechanism in bold.}
\label{tab:ablations_all}
\vspace{-2mm}
\setlength{\tabcolsep}{2.5pt}
\resizebox{\linewidth}{!}{%
\begin{tabular}{lc cccc | cc}
\toprule
 & & \multicolumn{4}{c|}{View Consistency} & \multicolumn{2}{c}{Observed Regions} \\
\cmidrule(r){3-8}
 & & Mat.~Ratio & Mat.~Ratio & Mat.~Pix. & MEt3R & LPIPS & PSNR \\
Routing & Gate & (co-rev.) $\uparrow$ & $\uparrow$ & (K) $\uparrow$ & $\downarrow$ & $\downarrow$ & $\uparrow$ \\
\midrule
Soft (Ext.~Attn.) & All & \textbf{0.748} & \textbf{0.745} & \textbf{723.5} & \textbf{0.082} & 0.286 & 17.31 \\
Soft (Ext.~Attn.) & Ours & 0.613 & 0.641 & 596.2 & 0.133 & \textbf{0.180} & \textbf{21.24} \\
\addlinespace[2pt]
Hard (Ours) & All & \textbf{0.754} & \textbf{0.753} & \textbf{731.4} & \textbf{0.082} & 0.302 & 17.14 \\
Hard (Ours) & Ours & 0.634 & 0.651 & 607.5 & 0.131 & \textbf{0.185} & \textbf{21.23} \\
\bottomrule
\end{tabular}%
}
\vspace{-6mm}

\end{table}

We ablate the two components of \method on ReCamMaster with two views, on 50 in-the-wild videos with three pairs of trajectories each. As all variants share the backbone and input video of the unmodified ReCamMaster, we additionally report LPIPS~\cite{zhang2018unreasonable} and PSNR between view 2 of each variant and that of the unmodified model, over the observed regions, denoted as Observed Regions in the tables. We first ablate the grounding gate, replacing the selection of the routed tokens with four variants: (1)~\emph{Random Gate} selects the same number of tokens per frame as our gate, at random positions; (2)~\emph{Pose-Only Gate} selects the tokens least visible from the input camera, computed from the camera poses alone; (3)~\emph{Geometry Gate} selects the tokens least covered by the input video when it is warped into the target view with depth estimated by Pi3X; and (4)~\emph{Fixed Threshold} replaces the per-frame threshold with a single fixed one. As shown in Tab.~\ref{tab:ablations_gate}, our gate yields the most consistent views. The \emph{Random Gate} is considerably less consistent in the co-revealed regions (0.492 against 0.634) and changes the observed regions more, demonstrating that the improvement depends on which tokens are routed. The \emph{Geometry Gate} is also less consistent, showing that the grounding score is better suited for routing than geometric visibility. The \emph{Pose-Only Gate} is less consistent as well, and changes the observed regions more than our gate. The \emph{Fixed Threshold} changes the observed regions less, but is less consistent.

We then ablate the routing, replacing it with Soft Routing, a joint softmax over the input video and the donor as in extended attention~\cite{khachatryan2023text2video, tewel2024training}, and applying each mechanism to all tokens or to those selected by our gate. Routing all tokens corresponds to the two simpler alternatives in Sec.~\ref{sec:intro}, namely conditioning the new view on the donor alone and sharing attention across views. As shown in Tab.~\ref{tab:ablations_all}, routing all tokens yields the most consistent views for both mechanisms, but substantially changes the observed regions. With our gate, both mechanisms keep observed regions closer to those of the unmodified model, raising their PSNR by about 4~dB. In this setting, our routing is more consistent than Soft Routing (114 of the 150 cases in co-revealed regions), since routed tokens attend to the donor and not to the input video. Additional ablations are in Sec.~\ref{sec:supp_comp}.

\subsection{Limitations}
\label{sec:limitations}

While \method improves the multi-view consistency of frozen camera-controlled models without training and without adding geometry estimation to the backbone, several limitations remain. First, \method inherits the limitations of the backbone it builds upon, and we expect its results to improve with stronger backbones. Second, it relies on the joint self-attention of the backbone, and its gate requires a frame in which the target camera coincides with the input camera. Extending it to other conditioning mechanisms, such as cross-attention, and to arbitrary target viewpoints represents a promising direction for future work. Third, running the parallel branch doubles the denoising time of each view after the first. Reducing this cost is an interesting direction for future work. Runtime analysis and failure cases are in Secs.~\ref{sec:runtime} and~\ref{sec:failure_cases}.

\section{Conclusion}
\label{sec:conclusion}

We presented \method, a training-free framework that improves the multi-view consistency of frozen camera-controlled video diffusion models. It adds no geometry estimation to the backbone, and instead uses the geometric correspondences implicit in its attention. Our key insight is that the attention of such a model already separates unobserved from observed content, and locates the corresponding content in a previously generated view. Across backbones and model families, \method yields more consistent views and better 4D reconstructions. We believe that this is a step toward virtual multi-camera filming and toward generating 4D worlds from casually captured videos.

{
    \small
    \bibliographystyle{ieeenat_fullname}
    \bibliography{main}
}

\clearpage
\appendix
\twocolumn[{\centering\Large\textbf{Appendix}\par\vspace{1.0em}}]

\noindent We provide additional implementation, evaluation, baseline and ablation details in Sec.~\ref{sec:supp_details}, present additional results in Sec.~\ref{sec:supp_results} and additional comparisons and ablations in Sec.~\ref{sec:supp_comp}, including a comparison with Memory-V2V~\cite{lee2026memory}, and analyze failure cases in Sec.~\ref{sec:failure_cases}.

\section{Additional Details}
\label{sec:supp_details}

\subsection{Implementation Details}
\label{sec:imp_details}

\medskip \noindent \textbf{Backbones.}
We apply \method to the official ReCamMaster~\cite{bai2025recammaster} (available at \href{https://github.com/KwaiVGI/ReCamMaster}{\nolinkurl{https://github.com/KwaiVGI/ReCamMaster}}), Vista4D~\cite{lin2026vista4d} (available at \href{https://github.com/Eyeline-Labs/Vista4D}{\nolinkurl{https://github.com/Eyeline-Labs/Vista4D}}) and AnyView~\cite{van2026anyview} (available at \href{https://github.com/TRI-ML/AnyView-DVS}{\nolinkurl{https://github.com/TRI-ML/AnyView-DVS}}) models, using the checkpoints provided by the authors. For ReCamMaster and Vista4D, we use the default 50-step denoising schedule and classifier-free guidance scale of 5.0, and for AnyView the default 35-step schedule without guidance. \seqname uses the same settings as Vista4D. The text prompts of ReCamMaster and Vista4D are one-sentence captions of the input videos, generated by Qwen3-VL~\cite{bai2025qwen3}. \method uses the same configuration for all backbones, except for the layer $\ell^{*}$. All results are generated with seed 0. All experiments are performed on a single NVIDIA A100 GPU (40GB VRAM).

\medskip \noindent \textbf{Grounding Gate.}
As described in Sec.~\ref{sec:grounding}, the grounding score is computed at a single self-attention layer $\ell^{*}$, selected once per model on 30 held-out videos that are disjoint from the evaluation set. For each layer, we measure the AUROC of the grounding score as a per-token classifier of the unobserved regions, obtained from a Pi3X~\cite{wang2026pi3permutationequivariantvisualgeometry} reconstruction, and select the layer with the highest AUROC. This yields $\ell^{*} = 18$ for ReCamMaster, $\ell^{*} = 37$ for Vista4D and $\ell^{*} = 18$ for AnyView. The reconstruction is used only for this one-time selection, and not at inference.

\medskip \noindent \textbf{Cross-View Attention Routing.}
As described in Sec.~\ref{sec:routing}, the parallel branch is a forward pass of the frozen model in which the latent of the input video is replaced by the clean latent of the donor. The remaining inputs are prepared as in the original pipeline of each model. For ReCamMaster, these are the camera embedding of the target trajectory and the text prompt. For Vista4D and \seqname, both branches additionally receive the same point-cloud render along the target trajectory. AnyView is also conditioned on the camera poses of its input video, and its parallel branch therefore receives the camera poses of the donor.

\subsection{Attention Analysis Details}
\label{sec:attn_details}

Following Sec.~\ref{sec:attention}, we analyze the attention of the unmodified ReCamMaster and Vista4D at the layer $\ell^{*}$ of each model, on 50 in-the-wild videos with two pairs of target trajectories each. For each pair, we generate view 2 with view 1 in the parallel branch and no token routed, such that the output is that of the unmodified model, and record the attention weights of both branches at five denoising steps. The corresponding point of a target token is obtained by reprojecting it into the input video or the donor with the Pi3X reconstruction. A token is counted as correct if its attention peak lies within two tokens of its corresponding point, and Chance reports the rate of a uniformly random token under the same criterion.

\subsection{Evaluation Details}
\label{sec:eval_details}

\medskip \noindent \textbf{Evaluation Protocol.}
The target trajectories span four types of camera motion (lateral translation, vertical translation, pan and arc), with rotations of up to $30^{\circ}$. They start at the input camera and are drawn from a fixed set of camera configurations shared by all videos. For AnyView, we use the scenes of the zero-shot split of AnyViewBench~\cite{van2026anyview}, with episodes from DROID, AssemblyHands and DDAD, and generate the views along our target trajectories, which start at the input camera, as required by our gate. All metrics are computed on every fourth frame and averaged over the cases.

\medskip \noindent \textbf{View Consistency Metrics.}
We compute dense correspondences between the frames of two views at the same timestep with RoMa~v2~\cite{edstedt2026roma}. Mat.~Ratio reports the ratio of pixels with an overlap probability above 0.5, and Mat.~Pix.~(K) reports the number of matching pixels (in thousands) with an overlap probability above 0.7, counted at the $1152 \times 864$ output resolution of RoMa~v2. MEt3R~\cite{asim2025met3r} is computed with the official implementation at a resolution of $256 \times 256$. With four views, the metrics are averaged over all pairs of views.

\medskip \noindent \textbf{Co-Revealed Regions.}
The co-revealed regions are obtained from a joint Pi3X reconstruction of the input video and the generated views. A pixel of a view is observed if its 3D point is visible in the input video, and the co-revealed region of a pair contains the remaining pixels of each view that are visible in the other view at the same frame. All methods are scored on the same co-revealed regions, namely the intersection of the regions of all methods.

\medskip \noindent \textbf{Fidelity and Camera Accuracy Metrics.}
Fidelity reports Mat.~Ratio between each generated view and the input video at the same timestep, over the observed regions. For camera accuracy, we estimate the camera poses of each generated view with Pi3X. RotErr reports the average geodesic rotation error (in degrees) and TransErr the average translation error against the target trajectory, after aligning the scale of the estimated trajectory.

\medskip \noindent \textbf{4D Reconstruction.}
We use 4D Gaussian Splatting~\cite{wu20244d} with the code provided by the authors (\href{https://github.com/hustvl/4DGaussians}{\nolinkurl{https://github.com/hustvl/4DGaussians}}), trained for 14{,}000 iterations on the input video and the three views that are not held out, with cameras and an initial point cloud estimated by Pi3X.

\subsection{Baseline Details}
\label{sec:baseline_details}

Below we provide all details needed to reproduce the baseline comparisons.

\medskip \noindent \textbf{TrajectoryCrafter.}
We use the official TrajectoryCrafter~\cite{yu2025trajectorycrafter} model as provided by the authors (\href{https://github.com/TrajectoryCrafter/TrajectoryCrafter}{\nolinkurl{https://github.com/TrajectoryCrafter/TrajectoryCrafter}}) with the default parameters.

\medskip \noindent \textbf{FreeOrbit4D.}
We use FreeOrbit4D~\cite{cao2026freeorbit4d} with the code provided by the authors (\href{https://github.com/VVeiCao/FreeOrbit4D}{\nolinkurl{https://github.com/VVeiCao/FreeOrbit4D}}) and the default parameters.

\medskip \noindent \textbf{ChronosObserver.}
As no code has been released, we reimplement ChronosObserver~\cite{wang2025chronosobserver} following the paper, on top of the official TrajectoryCrafter model, with depth and camera poses estimated by Mega-SAM~\cite{li2025megasam} (available at \href{https://github.com/mega-sam/mega-sam}{\nolinkurl{https://github.com/mega-sam/mega-sam}}). To support moving trajectories, the target camera at each frame is obtained by composing the estimated camera of the input video with the target pose at that frame.

\medskip \noindent \textbf{Zero4D.}
As no code has been released, we reimplement Zero4D~\cite{park2026zero4d} following the paper, on top of Stable Video Diffusion~\cite{blattmann2023stable} (available at \href{https://huggingface.co/stabilityai/stable-video-diffusion-img2vid-xt}{\nolinkurl{https://huggingface.co/stabilityai/stable-video-diffusion-img2vid-xt}}), with depth estimated by DepthCrafter~\cite{hu2025depthcrafter} (available at \href{https://github.com/Tencent/DepthCrafter}{\nolinkurl{https://github.com/Tencent/DepthCrafter}}). To support moving trajectories, the rows of its grid follow camera paths from the input camera through the target trajectories.

\medskip \noindent \textbf{\seqname.}
We construct \seqname from the dynamic scene expansion of Vista4D~\cite{lin2026vista4d}. For each view after the first, the previously generated views are added to the input video as the scene-expansion video. The 4D point cloud is then rebuilt from the input video and these views, and rendered along the trajectory of the new view.

\subsection{Ablation Details}
\label{sec:ablation_details}

Below we detail the ablation variants of Sec.~\ref{sec:ablations}.

\medskip \noindent \textbf{Random Gate.}
In each latent frame, we select the same number of tokens as our gate, at positions sampled uniformly at random once per video.

\medskip \noindent \textbf{Pose-Only Gate.}
For each token, we sample depths along its ray and measure the fraction of samples that fall inside the frustum of the input camera, using the camera poses alone. In each latent frame, we select the tokens with the lowest fraction, with the same number of tokens as our gate.

\medskip \noindent \textbf{Geometry Gate.}
We warp the input video into the target view with depth estimated by Pi3X and, in each latent frame, select the tokens that are least covered by the warped video, with the same number of tokens as our gate.

\medskip \noindent \textbf{Fixed Threshold.}
We replace the per-frame threshold with a single threshold of 0.316, selected on the held-out videos and shared by all frames and videos.

\medskip \noindent \textbf{Soft Routing.}
The selected tokens attend, in a single softmax, to the target tokens, the input-video tokens and the donor tokens, in every self-attention layer and at every denoising step. All other tokens attend as in the unmodified model.

\medskip \noindent \textbf{All Tokens.}
The routing mask selects every target token.

\begin{table}[!htb]
\centering
\caption{\textbf{Runtime.} Denoising time per view (in seconds) on a single NVIDIA A100 GPU (40GB VRAM), for each backbone without and with \method.}
\label{tab:supp_runtime}
\vspace{-2mm}
\setlength{\tabcolsep}{6pt}
\resizebox{\linewidth}{!}{%
\begin{tabular}{l cc}
\toprule
Backbone & Unmodified & + \textbf{\method} (Ours) \\
\midrule
ReCamMaster & 529 & 1082 \\
Vista4D & 1175 & 2363 \\
\seqname & 1169 & 2360 \\
AnyView & 17.6 & 35.4 \\
\bottomrule
\end{tabular}%
}
\vspace{-2mm}
\end{table}

\begin{table*}[t]
\centering
\caption{\textbf{Quantitative comparison with four views.} The view-consistency metrics are averaged over all pairs of views. Best three per column: \legendfirst, \legendsecond, \legendthird. $^\dagger$: our reimplementation.}

\label{tab:m4}
\vspace{-2mm}

\setlength{\tabcolsep}{4.5pt}
\resizebox{\textwidth}{!}{%
\begin{tabular}{l cccc | c | cc | ccc}
\toprule
 & \multicolumn{4}{c|}{View Consistency} & Fidelity & \multicolumn{2}{c|}{Camera Accuracy} & \multicolumn{3}{c}{Visual Quality} \\
\cmidrule(r){2-11}
Method & Mat.~Ratio~(co-rev.) $\uparrow$ & Mat.~Ratio $\uparrow$ & Mat.~Pix.~(K) $\uparrow$ & MEt3R $\downarrow$ & Mat.~Ratio $\uparrow$ & RotErr $\downarrow$ & TransErr $\downarrow$ & Imaging $\uparrow$ & Aesthetic $\uparrow$ & Smoothness $\uparrow$ \\
\midrule
TrajectoryCrafter & 0.162 & 0.352 & 297.4 & 0.316 & 0.586 & 8.54 & 0.257 & 0.603 & 0.485 & 0.958 \\
FreeOrbit4D & 0.093 & 0.232 & 181.1 & 0.383 & 0.288 & 5.79 & 0.292 & 0.670 & \third{0.496} & 0.968 \\
ChronosObserver$^\dagger$ & 0.438 & 0.410 & 353.1 & 0.281 & 0.560 & 9.82 & 0.301 & 0.571 & 0.474 & 0.949 \\
Zero4D$^\dagger$ & 0.299 & 0.400 & 373.9 & 0.342 & 0.515 & 9.57 & 0.326 & 0.673 & 0.418 & 0.944 \\
ReCamMaster & 0.236 & 0.430 & 381.6 & 0.235 & 0.617 & 4.91 & \first{0.219} & 0.652 & \second{0.507} & \first{0.977} \\
\quad + \textbf{\method} (Ours) & \first{0.584} & \first{0.517} & \first{474.6} & \first{0.202} & 0.609 & 5.11 & \second{0.243} & 0.649 & \first{0.508} & \second{0.976} \\
Vista4D & 0.289 & 0.470 & 424.9 & 0.218 & \first{0.677} & \third{4.83} & 0.252 & \second{0.678} & 0.495 & \third{0.972} \\
\quad + \textbf{\method} (Ours) & \third{0.481} & \second{0.497} & \second{454.6} & \second{0.205} & \second{0.672} & \third{4.83} & 0.256 & \first{0.679} & 0.494 & 0.971 \\
\seqname & 0.439 & 0.477 & 430.3 & 0.216 & \third{0.668} & \first{4.70} & \third{0.245} & \second{0.678} & 0.495 & \third{0.972} \\
\quad + \textbf{\method} (Ours) & \second{0.539} & \third{0.494} & \third{450.3} & \third{0.211} & 0.665 & \second{4.79} & 0.249 & \second{0.678} & 0.494 & 0.971 \\
\bottomrule
\end{tabular}%
}
    \vspace{-4mm}

\end{table*}

\begin{figure*}[t]
    \centering
    \includegraphics[width=\textwidth]{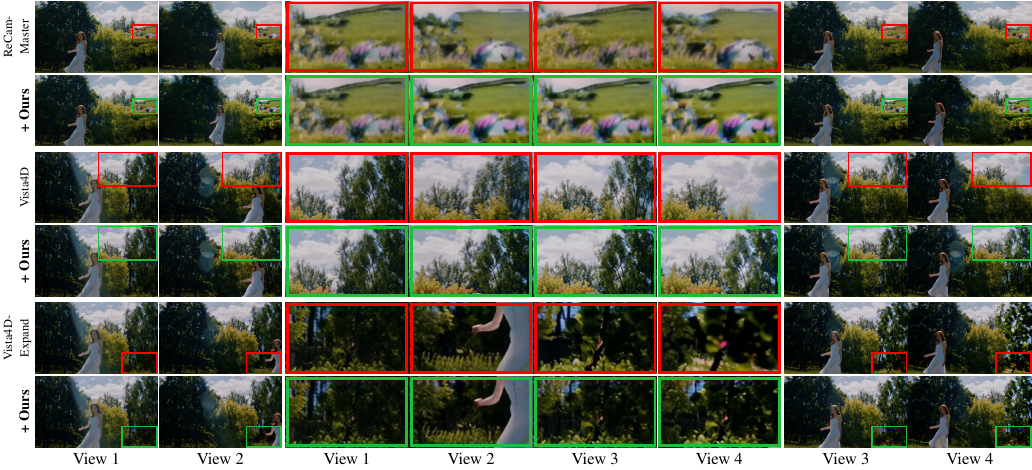}
    \vspace{-5mm}
    \caption{\textbf{Qualitative results with four views.} For each model, we show four views of a video at the same frame, without and with \method (outer columns), with the marked region of each view enlarged (inner columns). As highlighted by the \textcolor{red}{red boxes}, the unmodified models generate different content across the views, such as the flowers on the right for ReCamMaster, the trees at the top right for Vista4D and the foliage at the bottom right for \seqname. With \method (\textcolor[RGB]{24,152,48}{green boxes}), the four views are consistent in the unobserved regions.}
    \label{fig:supp_m4}
\end{figure*}

\subsection{Runtime Analysis}
\label{sec:runtime}

Tab.~\ref{tab:supp_runtime} reports the denoising time per view on a single NVIDIA A100 GPU (40GB VRAM). The first view is generated by the unmodified model. For each subsequent view, the parallel branch adds a forward pass at every denoising step, which doubles the denoising time on all backbones, from 529 to 1082 seconds for ReCamMaster and from 17.6 to 35.4 seconds for AnyView. As each view requires a single donor, this cost does not depend on the number of views.

\section{Additional Results}
\label{sec:supp_results}

We provide additional quantitative and qualitative results below.

\begin{table}[!htb]
\centering
\caption{\textbf{Appearance fidelity.} LPIPS and PSNR between view 2 and the input video warped into it, over the observed regions, with two views. With \method, the appearance fidelity remains close to that of the unmodified models. Best three per column: \legendfirst, \legendsecond{}, \legendthird. $\dagger$: our reimplementation.}
\label{tab:supp_app_fidelity}
\vspace{-2mm}
\setlength{\tabcolsep}{8pt}
\begin{tabular}{l cc}
\toprule
 & \multicolumn{2}{c}{App.~Fidelity} \\
\cmidrule(l){2-3}
Method & LPIPS $\downarrow$ & PSNR $\uparrow$ \\
\midrule
TrajectoryCrafter & 0.375 & 16.40 \\
FreeOrbit4D & 0.473 & 13.29 \\
ChronosObserver$^\dagger$ & 0.449 & 14.77 \\
Zero4D$^\dagger$ & 0.463 & 14.64 \\
ReCamMaster & 0.332 & 16.92 \\
\quad + \textbf{\method} (Ours) & 0.355 & 16.41 \\
Vista4D & \first{0.281} & \first{18.29} \\
\quad + \textbf{\method} (Ours) & \second{0.288} & \second{18.08} \\
\seqname & \third{0.291} & \third{18.03} \\
\quad + \textbf{\method} (Ours) & 0.296 & 17.87 \\
\bottomrule
\end{tabular}
\vspace{-2mm}
\end{table}

\begin{table*}[t]
\centering
\caption{\textbf{Seed comparison.} Per-video change of each metric between two seeds of the unmodified model (Seed) and between view 2 without and with \method (Ours), on 100 of the 300 cases. The metrics change less with \method than with a new seed. The smaller change of each pair is in bold.}
\label{tab:supp_seeds}
\vspace{-2mm}
\setlength{\tabcolsep}{3.5pt}
\resizebox{\textwidth}{!}{%
\begin{tabular}{l cc | cc cc | cc cc | cc cc cc}
\toprule
 & \multicolumn{2}{c|}{Fidelity} & \multicolumn{4}{c|}{App.~Fidelity} & \multicolumn{4}{c|}{Camera Accuracy} & \multicolumn{6}{c}{Visual Quality} \\
\cmidrule(r){2-17}
 & \multicolumn{2}{c|}{Mat.~Ratio} & \multicolumn{2}{c}{LPIPS} & \multicolumn{2}{c|}{PSNR} & \multicolumn{2}{c}{RotErr} & \multicolumn{2}{c|}{TransErr} & \multicolumn{2}{c}{Imaging} & \multicolumn{2}{c}{Aesthetic} & \multicolumn{2}{c}{Smoothness} \\
Backbone & Seed & Ours & Seed & Ours & Seed & Ours & Seed & Ours & Seed & Ours & Seed & Ours & Seed & Ours & Seed & Ours \\
\midrule
ReCamMaster & 0.043 & \textbf{0.027} & 0.037 & \textbf{0.027} & 0.93 & \textbf{0.57} & 2.32 & \textbf{1.23} & 0.153 & \textbf{0.119} & 0.024 & \textbf{0.013} & 0.022 & \textbf{0.010} & 0.001 & 0.001 \\
Vista4D & 0.015 & \textbf{0.008} & 0.014 & \textbf{0.005} & 0.63 & \textbf{0.20} & 0.33 & \textbf{0.23} & 0.059 & \textbf{0.040} & 0.018 & \textbf{0.007} & 0.011 & \textbf{0.006} & 0.002 & \textbf{0.001} \\
\seqname & 0.011 & \textbf{0.007} & 0.010 & \textbf{0.005} & 0.41 & \textbf{0.19} & 0.36 & \textbf{0.17} & 0.065 & \textbf{0.027} & 0.015 & \textbf{0.006} & 0.010 & \textbf{0.005} & 0.002 & \textbf{0.001} \\
AnyView & 0.223 & \textbf{0.037} & 0.123 & \textbf{0.038} & 2.43 & \textbf{0.64} & 2.90 & \textbf{2.33} & 0.041 & \textbf{0.022} & 0.061 & \textbf{0.024} & 0.051 & \textbf{0.025} & 0.004 & \textbf{0.001} \\
\bottomrule
\end{tabular}%
}
\vspace{-2mm}
\end{table*}

\begin{figure*}[t]
    \centering
    \includegraphics[width=\textwidth]{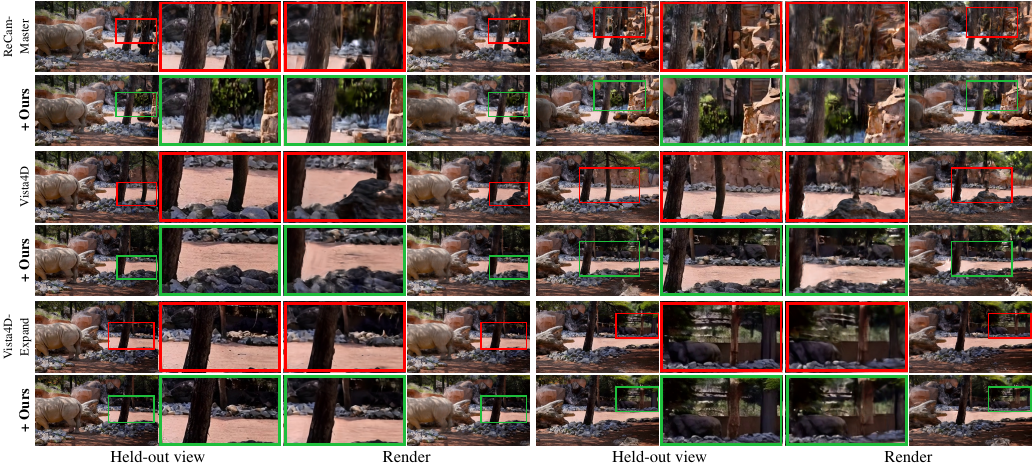}
    \vspace{-5mm}
    \caption{\textbf{4D reconstruction.} For each model, without and with \method, we show a held-out view and its render from the 4DGS~\cite{wu20244d} reconstruction at two timesteps (outer columns), with the marked region of each enlarged (inner columns). As highlighted by the \textcolor{red}{red boxes}, the renders of the unmodified models differ from the held-out views. For ReCamMaster and Vista4D, the trees are doubled and the rocks are smeared or replaced by a dark rock, and for \seqname, the fence at the back is blurred. With \method (\textcolor[RGB]{24,152,48}{green boxes}), the renders are closer to the held-out views.}
    \label{fig:supp_recon4d}
\end{figure*}

\begin{figure*}[t]
    \centering
    \includegraphics[width=\textwidth]{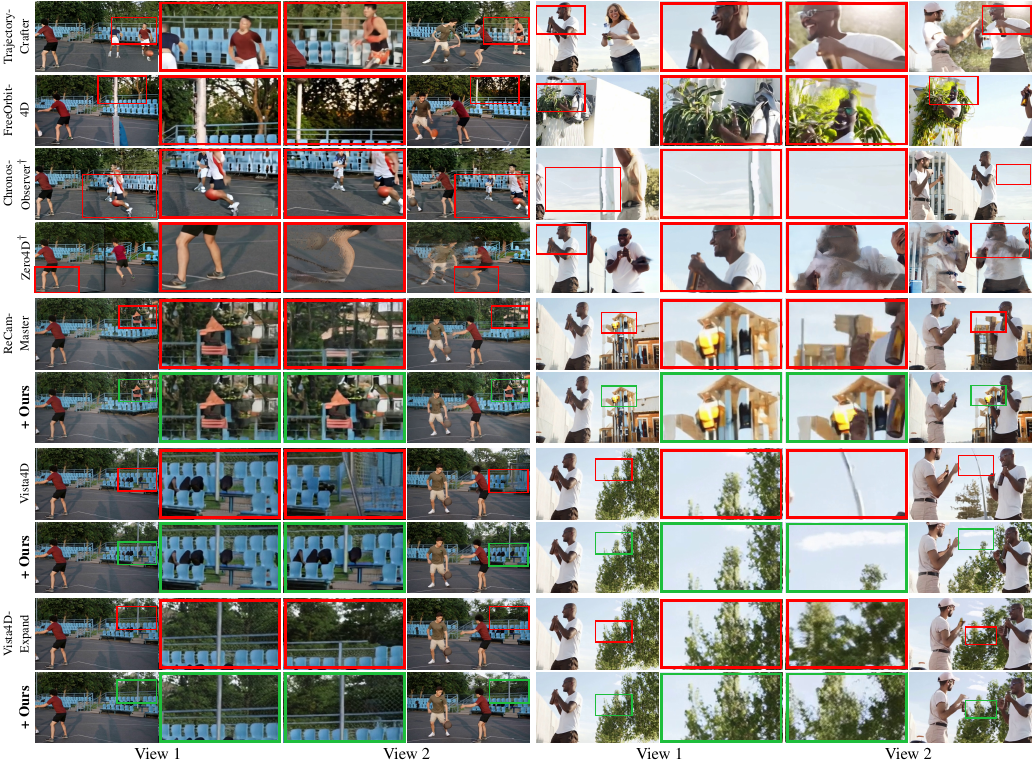}
    \vspace{-5mm}
    \caption{\textbf{Qualitative comparison with all baselines.} For each method, we show two views of two videos at the same frame (outer columns), with the marked region of each view enlarged next to it (inner columns). As highlighted by the \textcolor{red}{red boxes}, the unmodified backbones generate different content in the two views, such as the structure behind the court and the pole in front of the bleachers (left), and the structure behind the men and the pole above the tree (right), while TrajectoryCrafter, FreeOrbit4D, ChronosObserver and Zero4D distort the subjects and exhibit visual artifacts. With \method (\textcolor[RGB]{24,152,48}{green boxes}), the two views are consistent in the unobserved regions, on all three backbones. $\dagger$: our reimplementation.}
    \label{fig:supp_comparisons}
\end{figure*}

\begin{figure*}[t]
    \centering
    \includegraphics[width=\textwidth]{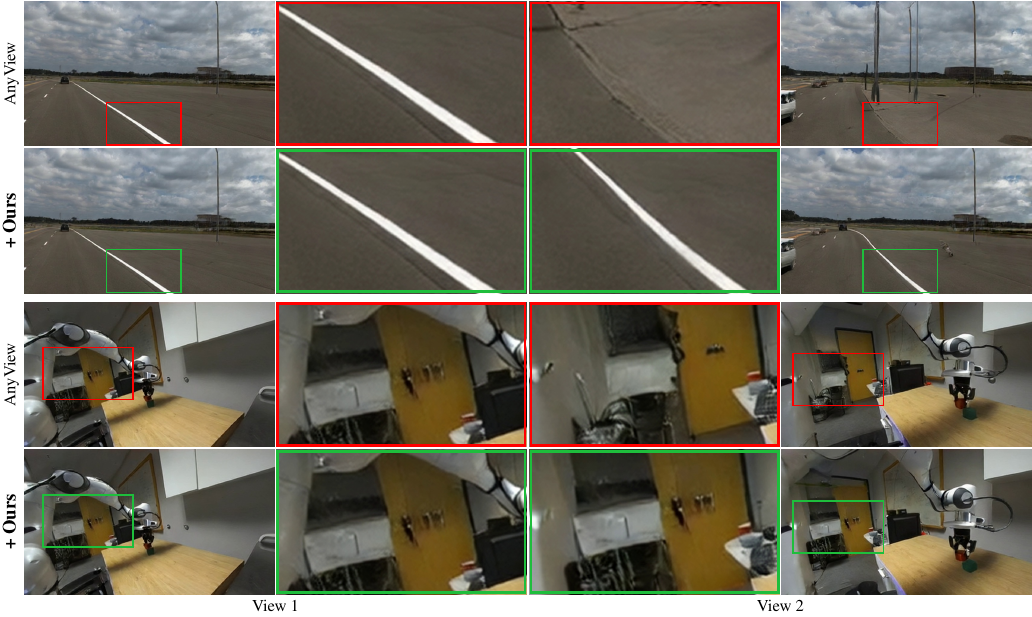}
    \vspace{-5mm}
    \caption{\textbf{Qualitative results on AnyViewBench.} For AnyView~\cite{van2026anyview} without and with \method, we show two views of a driving scene (top) and a robotic manipulation scene (bottom) at the same frame (outer columns), with the marked region of each view enlarged (inner columns). As highlighted by the \textcolor{red}{red boxes}, the unmodified AnyView generates different content in the two views, such as the shoulder lane (top) and the objects next to the door (bottom). With \method (\textcolor[RGB]{24,152,48}{green boxes}), the two views are consistent in the unobserved regions.}
    \label{fig:supp_anyview}
\end{figure*}

\smallskip
\noindent \textbf{Four Views.}
Tab.~\ref{tab:m4} complements Tab.~\ref{tab:m2} and reports all metrics with four views. As with two views, \method improves every view-consistency metric of every model it is applied to. For ReCamMaster, Mat.~Ratio in co-revealed regions increases from 0.236 to 0.584, and for Vista4D from 0.289 to 0.481. At the same time, fidelity, camera accuracy and visual quality remain close to those of the unmodified models. Fig.~\ref{fig:supp_m4} shows a qualitative example. The unmodified models generate different content across the four views, while with \method the four views are consistent.

\smallskip
\noindent \textbf{Per-Case Results.}
We further report how often \method improves a case. With two views, it increases Mat.~Ratio in co-revealed regions in 283 of the 300 cases for ReCamMaster (94\%), 276 for Vista4D (92\%), 258 for \seqname (86\%) and 261 for AnyView (87\%).

\smallskip
\noindent \textbf{Appearance Fidelity.}
In addition to the fidelity metric, we report an appearance-based measure, which we term appearance fidelity (App.~Fidelity). We warp the input video into view 2 with the Pi3X reconstruction, and report the LPIPS~\cite{zhang2018unreasonable} and PSNR between view 2 and the warped input, over the observed regions. As shown in Tab.~\ref{tab:supp_app_fidelity}, the methods are ranked as in Tab.~\ref{tab:m2}, and the appearance fidelity of each backbone with \method remains close to that of the unmodified model, supporting our fidelity results. Although it decreases slightly with \method, this change is smaller than the change between two seeds (Tab.~\ref{tab:supp_seeds}).

\begin{table}[!htb]
\centering
\caption{\textbf{Per-pair comparison with four views.} Mat.~Ratio in co-revealed regions, computed as in Tab.~\ref{tab:m2} separately for the pairs that consist of a view and its donor (Donor pairs) and for the remaining pairs (Non-donor pairs). Tab.~\ref{tab:m2} pools the pixels of all six pairs of each case, so its values are not the mean of the two columns. \method improves both. The better result of each model is in bold.}
\label{tab:supp_pairs}
\vspace{-2mm}
\setlength{\tabcolsep}{6pt}
\resizebox{\linewidth}{!}{%
\begin{tabular}{l cc}
\toprule
 & \multicolumn{2}{c}{Mat.~Ratio (co-rev.) $\uparrow$} \\
\cmidrule(l){2-3}
Method & Donor pairs & Non-donor pairs \\
\midrule
ReCamMaster & 0.264 & 0.188 \\
\quad + \textbf{\method} (Ours) & \textbf{0.601} & \textbf{0.499} \\
Vista4D & 0.306 & 0.307 \\
\quad + \textbf{\method} (Ours) & \textbf{0.506} & \textbf{0.435} \\
\seqname & 0.456 & 0.415 \\
\quad + \textbf{\method} (Ours) & \textbf{0.563} & \textbf{0.464} \\
\bottomrule
\end{tabular}%
}
\vspace{-2mm}
\end{table}

\smallskip
\noindent \textbf{Seed Comparison.}
We generate view 2 of each unmodified model with a second seed, on 100 of the 300 cases, and measure, per video, the change of each metric between the two seeds (Seed) and between view 2 without and with \method (Ours). As shown in Tab.~\ref{tab:supp_seeds}, the camera errors change less with \method than with a new seed, for every backbone. For ReCamMaster, RotErr changes by $1.23^{\circ}$ with \method and by $2.32^{\circ}$ with a new seed. The same holds for fidelity (0.027 against 0.043 for ReCamMaster) and for appearance fidelity (0.57~dB against 0.93~dB), and the visual quality scores change by about half as much as with a new seed. Finally, we compare the observed regions directly. On the videos of this comparison, view 2 with \method remains close to view 2 of the unmodified ReCamMaster in these regions, with a PSNR of 21.95~dB, whereas two seeds of the unmodified model reach only 14.62~dB. \method therefore changes the observed regions considerably less than a new seed does.

\smallskip
\noindent \textbf{Per-Pair Comparison.}
With four views, three of the six pairs of views consist of a view and its donor. Tab.~\ref{tab:supp_pairs} reports Mat.~Ratio in co-revealed regions separately for these pairs and for the remaining pairs, without and with \method. Each column is computed as in Tab.~\ref{tab:m2}, on its pairs alone. As Tab.~\ref{tab:m2} pools the pixels of all six pairs of each case, its values are not the mean of the two columns. \method improves both for every backbone. For ReCamMaster, the donor pairs improve from 0.264 to 0.601 and the remaining pairs from 0.188 to 0.499, demonstrating that the improvement extends to pairs in which neither view is the other's donor.

\begin{table}[!htb]
\centering
\caption{\textbf{Denoising schedule ablation.} We apply the routing only in the first half (0.0--0.5) or only in the second half (0.5--1.0) of the denoising process, on ReCamMaster with two views. The Observed Regions columns compare view 2 of each variant with that of the unmodified model, over the pixels visible in the input video. Routing at all steps yields the most consistent views. Best in bold.}
\label{tab:supp_schedule}
\vspace{-3mm}
\setlength{\tabcolsep}{2.5pt}
\resizebox{\linewidth}{!}{%
\begin{tabular}{l cccc | cc}
\toprule
 & \multicolumn{4}{c|}{View Consistency} & \multicolumn{2}{c}{Observed Regions} \\
\cmidrule(r){2-7}
 & Mat.~Ratio & Mat.~Ratio & Mat.~Pix. & MEt3R & LPIPS & PSNR \\
Routed steps & (co-rev.) $\uparrow$ & $\uparrow$ & (K) $\uparrow$ & $\downarrow$ & $\downarrow$ & $\uparrow$ \\
\midrule
0.0--0.5 & 0.537 & 0.619 & 564.5 & 0.146 & 0.178 & 21.54 \\
0.5--1.0 & 0.429 & 0.550 & 495.4 & 0.173 & \textbf{0.063} & \textbf{30.28} \\
0.0--1.0 (\textbf{\method}, Ours) & \textbf{0.634} & \textbf{0.651} & \textbf{607.5} & \textbf{0.131} & 0.185 & 21.23 \\
\bottomrule
\end{tabular}%
}
\vspace{-2mm}
\end{table}

\begin{table*}[t]
\centering
\caption{\textbf{Extended routing ablations.} We extend Tab.~\ref{tab:ablations_all} with fidelity, appearance fidelity and camera accuracy. Both mechanisms are applied to all tokens (All) or to those selected by our gate (Ours). The Observed Regions columns compare view 2 of each variant with that of the unmodified model, and App.~Fidelity compares it with the input video warped into the view. Routing all tokens lowers the fidelity, the appearance fidelity and the camera accuracy compared with our gate. Best per mechanism in bold.}
\label{tab:supp_routing}
\vspace{-2mm}
\setlength{\tabcolsep}{3.5pt}
\resizebox{\textwidth}{!}{%
\begin{tabular}{lc cccc | cc | c | cc | cc}
\toprule
 & & \multicolumn{4}{c|}{View Consistency} & \multicolumn{2}{c|}{Observed Regions} & Fidelity & \multicolumn{2}{c|}{App.~Fidelity} & \multicolumn{2}{c}{Camera Accuracy} \\
\cmidrule(r){3-13}
Routing & Gate & \makecell[b]{Mat.~Ratio\\(co-rev.)~$\uparrow$} & Mat.~Ratio $\uparrow$ & \makecell[b]{Mat.~Pix.\\(K)~$\uparrow$} & MEt3R $\downarrow$ & LPIPS $\downarrow$ & PSNR $\uparrow$ & Mat.~Ratio $\uparrow$ & LPIPS $\downarrow$ & PSNR $\uparrow$ & RotErr $\downarrow$ & TransErr $\downarrow$ \\
\midrule
Soft (Ext.~Attn.) & All & \textbf{0.748} & \textbf{0.745} & \textbf{723.5} & \textbf{0.082} & 0.286 & 17.31 & 0.586 & 0.409 & 14.94 & 6.49 & 0.330 \\
Soft (Ext.~Attn.) & Ours & 0.613 & 0.641 & 596.2 & 0.133 & \textbf{0.180} & \textbf{21.24} & \textbf{0.597} & \textbf{0.381} & \textbf{15.69} & \textbf{5.65} & \textbf{0.295} \\
\addlinespace[2pt]
Hard (Ours) & All & \textbf{0.754} & \textbf{0.753} & \textbf{731.4} & \textbf{0.082} & 0.302 & 17.14 & 0.577 & 0.419 & 14.84 & 6.57 & 0.345 \\
Hard (Ours) & Ours & 0.634 & 0.651 & 607.5 & 0.131 & \textbf{0.185} & \textbf{21.23} & \textbf{0.594} & \textbf{0.383} & \textbf{15.64} & \textbf{5.74} & \textbf{0.301} \\
\bottomrule
\end{tabular}%
}
\vspace{-2mm}
\end{table*}

\begin{figure*}[t]
    \centering
    \includegraphics[width=\textwidth]{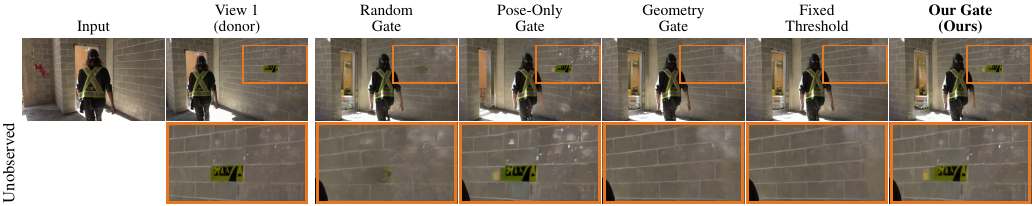}
    \vspace{-5mm}
    \caption{\textbf{Qualitative gate ablations.} We show the input video and view 1 (the donor), followed by view 2 of each gate variant, at the same frame, with the marked unobserved region enlarged below. The Random Gate, the Geometry Gate and the Fixed Threshold do not generate the sign of the donor, and the Pose-Only Gate adds white marks on the wall around it, while with our gate the region is consistent with the donor.}
    \label{fig:supp_ablations_gate}
\end{figure*}

\begin{figure*}[t]
    \centering
    \includegraphics[width=\textwidth]{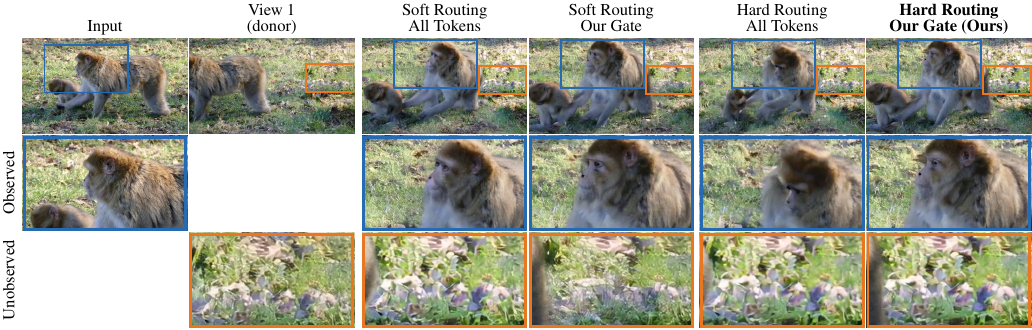}
    \vspace{-5mm}
    \caption{\textbf{Qualitative routing ablations.} We show the input video and view 1 (the donor), followed by view 2 of each routing variant, at the same frame. The marked observed region (\textcolor[RGB]{38,107,178}{blue}) is compared with the input video, and the marked unobserved region (\textcolor[RGB]{232,119,34}{orange}) with the donor. Routing all tokens changes the pose of the head, which is level in the input video, and is tilted up with Soft Routing and turned down with Hard Routing. With our gate, the head remains level for both mechanisms. In the unobserved region, Soft Routing with our gate is less consistent with the donor, generating grass in place of the flowers, while our routing generates the flowers of the donor.}
    \label{fig:supp_ablations_routing}
\end{figure*}

\smallskip
\noindent \textbf{4D Reconstruction.}
Fig.~\ref{fig:supp_recon4d} shows held-out views rendered from the reconstructions of Sec.~\ref{sec:recon4d}. As the remaining views of the unmodified models do not agree with the held-out view in the unobserved regions, their renders exhibit artifacts, such as doubled trees and smeared rocks for ReCamMaster and Vista4D, and a blurred fence at the back for \seqname. With \method, the renders are closer to the held-out views, in line with Tab.~\ref{tab:recon4d}.

\section{Additional Comparisons and Ablations}
\label{sec:supp_comp}

We provide additional comparisons and ablations below.

\smallskip
\noindent \textbf{Comparison with All Baselines.}
Fig.~\ref{fig:supp_comparisons} extends Fig.~\ref{fig:qual_m2} to all baselines and to an additional video. As in Fig.~\ref{fig:qual_m2}, the unmodified backbones generate different content in the two views, and with \method the two views are consistent in the unobserved regions, on all three backbones.

\smallskip
\noindent \textbf{Results on AnyViewBench.}
Fig.~\ref{fig:supp_anyview} shows results on AnyView~\cite{van2026anyview}, without and with \method. The unmodified model generates different content in the two views, while with \method the two views are consistent in the unobserved regions, in both the driving and the robotic manipulation scenes.

\smallskip
\noindent \textbf{Denoising Schedule Ablation.}
We ablate the denoising steps at which the routing is applied, routing only in the first half (0.0--0.5) or only in the second half (0.5--1.0) of the denoising process. As shown in Tab.~\ref{tab:supp_schedule}, both variants are less consistent than routing at all steps (0.537 and 0.429 against 0.634 in the co-revealed regions), demonstrating that the routing contributes throughout the denoising process. Routing only in the second half changes the observed regions less, but is the least consistent.

\smallskip
\noindent \textbf{Routing Ablations.}
Tab.~\ref{tab:supp_routing} extends Tab.~\ref{tab:ablations_all} with fidelity, appearance fidelity and camera accuracy. Routing all tokens lowers the fidelity and the appearance fidelity and increases the camera errors compared with our gate, for both mechanisms (14.84~dB against 15.64~dB and $6.57^{\circ}$ against $5.74^{\circ}$ for our routing). With our gate, our routing is more consistent than Soft Routing (0.634 against 0.613).

\smallskip
\noindent \textbf{Qualitative Gate Ablations.}
Fig.~\ref{fig:supp_ablations_gate} shows view 2 of the gate variants of Tab.~\ref{tab:ablations_gate}, next to the input video and the donor. The Random Gate, the Geometry Gate and the Fixed Threshold do not generate the sign of the donor, and the Pose-Only Gate adds white marks on the wall around it, while with our gate the region is consistent with the donor.

\smallskip
\noindent \textbf{Qualitative Routing Ablations.}
Fig.~\ref{fig:supp_ablations_routing} shows view 2 of the routing variants of Tab.~\ref{tab:ablations_all}, next to the input video and the donor. Routing all tokens changes the observed regions, such as the pose of the head, which is level in the input video. With our gate, the head remains level for both mechanisms, but Soft Routing is less consistent with the donor in the unobserved region, where it generates grass in place of the flowers, while our routing generates the flowers of the donor.

\setcounter{dbltopnumber}{3} %
\begin{table*}[t]
\centering
\caption{\textbf{Comparison with Memory-V2V with two and four views.} The metrics are those of Tab.~\ref{tab:m2}. As the co-revealed regions are intersected over all methods, the co-revealed values of ReCamMaster differ from Tab.~\ref{tab:m2}. Without any training, \method on the frozen ReCamMaster yields more consistent views than Memory-V2V, and applied on top of Memory-V2V it improves all of its view-consistency metrics. Best in bold.}
\label{tab:supp_memv2v}
\vspace{-3mm}

\setlength{\tabcolsep}{3.5pt}
\resizebox{\textwidth}{!}{%
\begin{tabular}{l cccc | c | cc | ccc | cccc}
\toprule
 & \multicolumn{10}{c|}{Two views} & \multicolumn{4}{c}{Four views} \\
\cmidrule(lr){2-11}\cmidrule(l){12-15}
 & \multicolumn{4}{c|}{View Consistency} & Fidelity & \multicolumn{2}{c|}{Camera Accuracy} & \multicolumn{3}{c|}{Visual Quality} & \multicolumn{4}{c}{View Consistency} \\
\cmidrule(r){2-15}
Method & \makecell[b]{Mat.~Ratio\\(co-rev.)~$\uparrow$} & Mat.~Ratio $\uparrow$ & \makecell[b]{Mat.~Pix.\\(K)~$\uparrow$} & MEt3R $\downarrow$ & Mat.~Ratio $\uparrow$ & RotErr $\downarrow$ & TransErr $\downarrow$ & Imaging $\uparrow$ & Aesthetic $\uparrow$ & Smoothness $\uparrow$ & \makecell[b]{Mat.~Ratio\\(co-rev.)~$\uparrow$} & Mat.~Ratio $\uparrow$ & \makecell[b]{Mat.~Pix.\\(K)~$\uparrow$} & MEt3R $\downarrow$ \\
\midrule
ReCamMaster & 0.259 & 0.476 & 417.0 & 0.214 & 0.617 & 4.75 & 0.251 & 0.657 & \textbf{0.523} & \textbf{0.979} & 0.293 & 0.430 & 381.6 & 0.235 \\
\quad + \textbf{\method} (Ours) & \textbf{0.654} & \textbf{0.594} & 544.6 & \textbf{0.168} & 0.609 & 5.35 & 0.292 & 0.656 & 0.522 & \textbf{0.979} & 0.637 & \textbf{0.517} & 474.6 & \textbf{0.202} \\
\midrule
Memory-V2V & 0.611 & 0.574 & 530.1 & 0.188 & \textbf{0.622} & \textbf{4.33} & \textbf{0.238} & \textbf{0.671} & 0.513 & 0.972 & 0.603 & 0.501 & 459.5 & 0.208 \\
\quad + \textbf{\method} (Ours) & 0.642 & 0.586 & \textbf{547.1} & 0.183 & 0.613 & 4.43 & 0.254 & \textbf{0.671} & 0.512 & 0.972 & \textbf{0.646} & 0.514 & \textbf{475.9} & \textbf{0.202} \\
\bottomrule
\end{tabular}%
}
\vspace{-3mm}
\end{table*}

\begin{figure}[t]
    \centering
    \includegraphics[width=\linewidth]{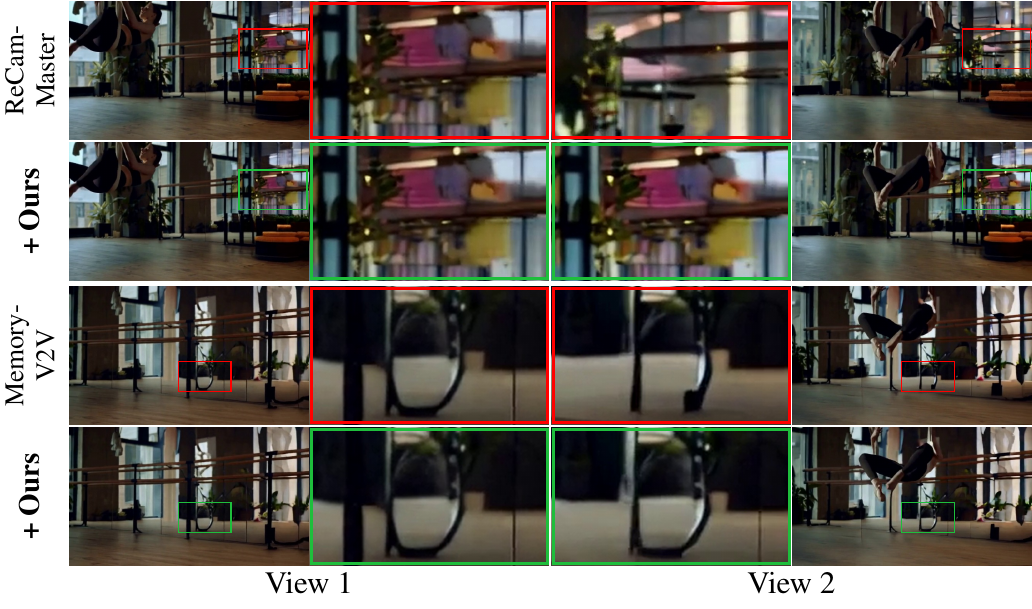}
    \vspace{-5mm}
    \caption{\textbf{Qualitative comparison with Memory-V2V.} For ReCamMaster and Memory-V2V, without and with \method, we show two views of a video at the same frame, with the marked region of each view enlarged next to it. As highlighted by the \textcolor{red}{red boxes}, both models generate different content in the two views, such as the shelf for ReCamMaster and the hoop for Memory-V2V. With \method (\textcolor[RGB]{24,152,48}{green boxes}), the two views are consistent in the unobserved regions, on both models.}
    \label{fig:supp_memv2v}
\end{figure}

\begin{figure}[t]
    \centering
    \includegraphics[width=\linewidth]{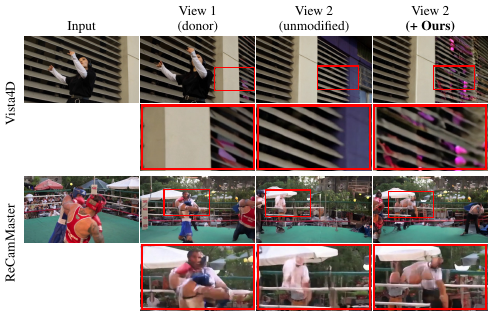}
    \vspace{-5mm}
    \caption{\textbf{Failure cases.} For each case, we show the input video, view 1 (the donor), and view 2 of the backbone without and with \method, with the marked region of each view enlarged below it. In the top case, an artifact in the donor, magenta streaks between the louvers, is propagated to view 2 with \method, where the unobserved region is larger. In the bottom case, ReCamMaster distorts the people in view 1, and they remain distorted in view 2, without and with \method.}
    \label{fig:supp_failure}
\end{figure}

\smallskip
\noindent \textbf{Comparison with Memory-V2V.}
Memory-V2V~\cite{lee2026memory} is a trained method, which fine-tunes ReCamMaster on multi-view video data to condition each view on a memory of the previously generated views. In contrast, \method is training-free and plug-and-play, and is applied to frozen models without any multi-view data. We use the official model (\href{https://github.com/DoHunLee1/Memory-V2V}{\nolinkurl{https://github.com/DoHunLee1/Memory-V2V}}) with the default parameters. We compare Memory-V2V with \method on the frozen ReCamMaster, and further apply \method on top of Memory-V2V itself, as to the other backbones, with $\ell^{*} = 25$, selected as described in Sec.~\ref{sec:imp_details}. Both branches receive the same memory of the previously generated views, and the grounding score is computed from the attention to the input video. As shown in Tab.~\ref{tab:supp_memv2v}, \method on the frozen ReCamMaster yields more consistent views than Memory-V2V, with both two and four views. This holds in the co-revealed regions (0.654 against 0.611) and equally for Mat.~Ratio, Mat.~Pix. and MEt3R, which are computed over the full views. Applied on top of Memory-V2V, \method further improves all of these metrics, while its fidelity, camera accuracy and visual quality remain close to those of Memory-V2V. \method is therefore complementary to training on multi-view video data. As the co-revealed regions are intersected over all methods (Sec.~\ref{sec:eval_details}), their values for ReCamMaster differ from Tab.~\ref{tab:m2}. Fig.~\ref{fig:supp_memv2v} shows that both models generate different content in the unobserved regions of the two views, while with \method the views are consistent, on both ReCamMaster and Memory-V2V.

\section{Failure Cases}
\label{sec:failure_cases}

As discussed in Sec.~\ref{sec:limitations}, \method inherits the limitations of the backbone it builds upon. Fig.~\ref{fig:supp_failure} illustrates two such cases.

\medskip \noindent \textbf{Artifacts in the Donor.}
\method aligns the unobserved content of each new view with its donor, which is generated by the backbone. Artifacts in the donor are therefore propagated to the subsequent views. In Fig.~\ref{fig:supp_failure} (top), view 1 of Vista4D contains magenta streaks between the louvers in its unobserved region, which reappear in view 2 with \method, where this region is larger.

\medskip \noindent \textbf{Backbone Quality.}
\method does not improve the visual quality of the backbone. In Fig.~\ref{fig:supp_failure} (bottom), ReCamMaster distorts the people in view 1, and they remain distorted in view 2, without and with \method. We expect both cases to improve with stronger backbones.

\end{document}